\documentclass[11pt]{article}

\usepackage[preprint]{acl}

\usepackage{times}
\usepackage{latexsym}
\usepackage[T1]{fontenc}
\usepackage[utf8]{inputenc}
\usepackage{microtype}
\usepackage{inconsolata}

\usepackage{graphicx}
\usepackage{booktabs}
\usepackage{multirow}
\usepackage{nicefrac}
\usepackage{amsmath}
\usepackage{amssymb}
\usepackage{subcaption}
\usepackage{algorithm}
\usepackage{algpseudocode}
\usepackage{enumitem}
\usepackage{booktabs}
\usepackage[most]{tcolorbox}
\usepackage{xcolor}
\usepackage{colortbl}

\usepackage{amsmath,amsfonts,bm}

\def\eqref#1{equation~\ref{#1}}

\def\1{\bm{1}}

\DeclareMathAlphabet{\mathsfit}{\encodingdefault}{\sfdefault}{m}{sl}
\SetMathAlphabet{\mathsfit}{bold}{\encodingdefault}{\sfdefault}{bx}{n}

\title{Beyond News Sentiment: Decoupling Fact, Belief, and Price for Uncertainty-Aware LLM Trading}
\author{Xinyue Shen \quad HaoWen Deng \quad Xiaoling Hao \\
  Shanghai University of Finance and Economics}

\begin{document}

\maketitle

\begin{abstract}

Large language model (LLM) trading agents increasingly process breaking news and social streams, yet text-mediated pipelines conflate claim veracity, echo-amplified crowd belief, and market pricing, causing costly hype chasing or panic selling. We observe that sustainable event-driven edge arises not from raw sentiment, but from explicit gaps among grounded facts, crowd consensus, and priced-in expectations, paired with restraint under thin margins. Accordingly, we propose \textbf{FBPA} (\textbf{F}act--\textbf{B}elief--\textbf{P}rice--\textbf{A}ction), a cognitively decoupled multi-agent framework combining LLM reasoning with supervised numerical control across causal snapshots. FBPA estimates 3-month event corroboration probabilities via a supervised text-based estimator, aligns crowd belief and market-implied expectations onto $[0,1]$ to expose hype and mispricing probability gaps, and pairs centralized managerial auditing with an asymmetric friction-aware execution policy. Evaluated on dual-LLM annotated, spot-checked US (US200, including its held-out US100-OOS half) and Chinese A-share (CN100) benchmarks across DeepSeek-v4.1-flash and GPT-5.2 under $0.1\%$ one-sided fees, FBPA outperforms seven baselines on both backbones---achieving $+0.4591\%$ 5-day net return ($0.3454$ Sharpe) on US200, $+0.5491\%$ ($0.3728$) on US100-OOS, and $+0.4593\%$ ($0.3078$) on CN100 with DeepSeek---while ablations, fee-tier, 15-day, noise, and de-identification analyses support robustness across settings.

\end{abstract}

\section{Introduction}

Financial markets are jointly driven by structured price-volume dynamics and unstructured news and social streams \cite{tetlock2007giving,barber2008all}. Thanks to strong language understanding and reasoning capabilities, financial language models \cite{araci2019finbert,wu2023bloomberggpt,yang2023fingpt,xie2023pixiu} and large language models (LLMs) have become vital quantitative tools for headline return forecasting \cite{lopezlira2026chatgpt}, financial statement analysis \cite{kim2024financial}, and explainable equity prediction \cite{koa2024sep}.

\begin{figure}[t]
    \centering
    \includegraphics[width=\columnwidth]{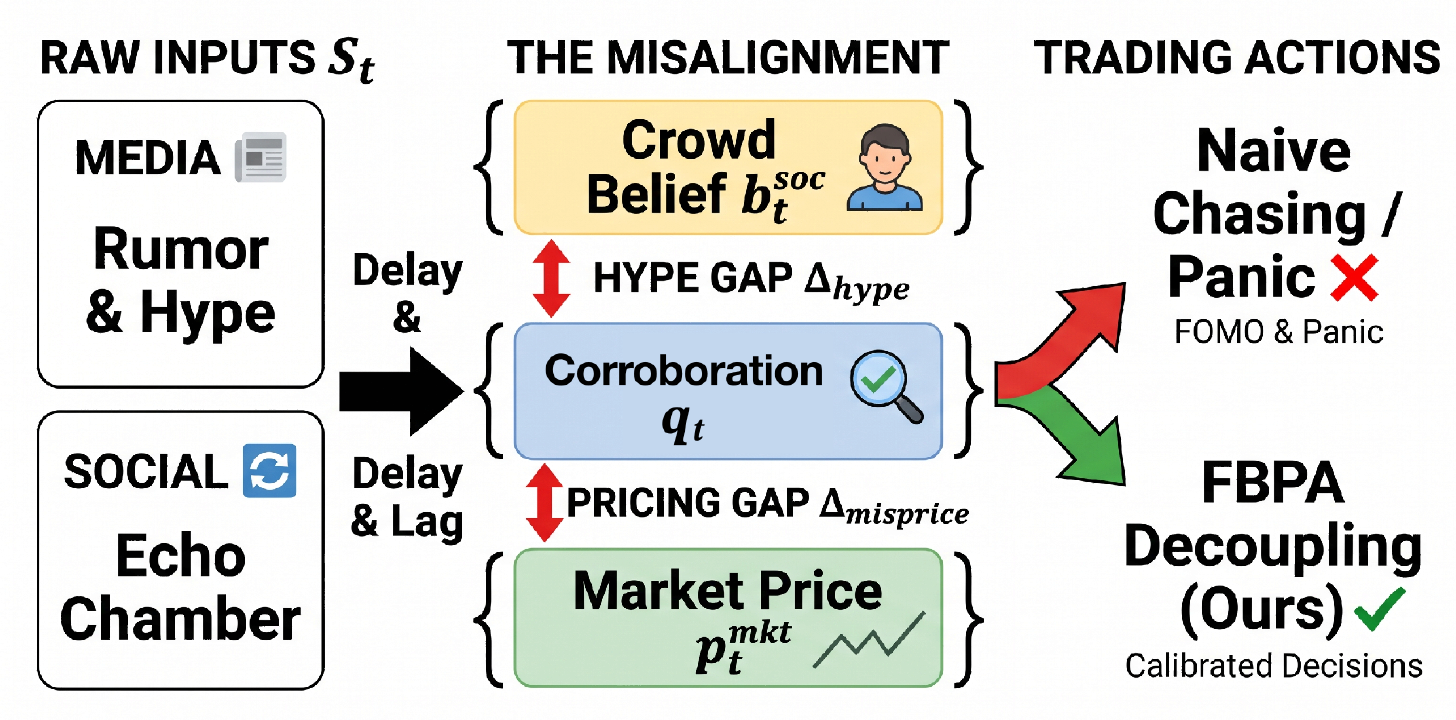}
    \caption{Illustration of how unverified news and social echo chambers cause grounded event corroboration, crowd belief, and market pricing to diverge, pushing reactive agents into costly FOMO chasing or panic selling under realistic trading friction.}
    \label{fig:motivation}
\end{figure}

Recent LLM trading agents extend these capabilities to sequential portfolio management \cite{li2025investorbench}: single-agent systems such as FinMem \cite{yu2024finmem} and FinAgent \cite{zhang2024finagent} leverage cognitive memory and multimodal reflection, while multi-agent frameworks like FINCON \cite{yu2024fincon}, TradingAgents \cite{xiao2024tradingagents}, and Trading-R1 \cite{xiao2025tradingr1} coordinate specialized analysts and bull-bear debates. However, existing agents largely focus on data summarization, news interpretation, and qualitative debate, rarely accounting for whether a breaking claim is actually verified or how repeated coverage distorts retail sentiment and market pricing. Since LLMs are vulnerable to repetition-biased claims \cite{schuster2026whose} and poorly calibrated confidence \cite{xiong2024can}, text-reactive agents risk mistaking hype for truth. Meanwhile, rumor studies \cite{ahern2015rumor} and market simulations \cite{zhang2024stockagent,yang2025twinmarket,piao2026marketsim} document retail-driven volatility but do not directly address friction-aware real-world equity trading under transaction costs.

We observe that sustainable event-driven edge arises not from isolated news sentiment, but from explicit gaps among grounded event corroboration, crowd belief, and market price absorption---paired with disciplined restraint under thin margins. Guided by this insight, we propose \textbf{FBPA} (\textbf{F}act--\textbf{B}elief--\textbf{P}rice--\textbf{A}ction), a cognitively decoupled multi-agent framework combining LLM semantic analysis with supervised numerical control across causal snapshots. Its \emph{Fact Layer} decomposes atomic claims, tags source roles, and estimates 3-month event corroboration probabilities from parsed claim and textual features via an architecture-agnostic supervised estimator. Its \emph{Belief-and-Price Layer} estimates crowd-perceived and market-implied 3-month event corroboration probabilities on a unified $[0,1]$ scale to expose hype and mispricing gaps. Finally, its \emph{Action Layer} pairs a Portfolio Manager---conducting targeted audits and multi-sample short-horizon return synthesis---with an asymmetric friction-aware execution policy and versioned decision cards across days.

We evaluate FBPA on US equity (US200, with a corresponding held-out US100-OOS split) and China A-share (CN100) benchmarks across DeepSeek and GPT-5.2 against seven baselines under $0.1\%$ one-way fees. FBPA leads both markets and backbones in 5-day net returns and event-level Sharpe ratios, achieving $+0.4591\%$ (Sharpe $0.3454$) on US200, $+0.5491\%$ ($0.3728$) on US100-OOS, and $+0.4593\%$ ($0.3078$) on CN100. Stock-clustered paired bootstrap tests confirm statistically significant gains over all six active baselines ($p \le 0.0301$), with positive net returns across $0.10\%$--$0.30\%$ one-sided fees. Ablations empirically confirm the synergy of calibration and LLM oversight, while 15-day horizons, cross-stock noise, and identity de-identification further demonstrate multi-day and noise robustness on US100.

Our main contributions are threefold:
\begin{itemize}[leftmargin=2em]
    \item \textbf{Cognitively Decoupled Event Framework.} We formalize event-driven sequential trading as Fact--Belief--Price--Action decoupling around a shared 3-month event corroboration proposition, separating calibrated text corroboration from crowd hype and market pricing gaps on a unified probability scale.
    \item \textbf{Hybrid Numerical--Semantic Execution.} We pair an architecture-agnostic text-based probability estimator with Portfolio Manager targeted inquiry, multi-sample horizon synthesis, and an asymmetric hysteretic friction-aware policy, balancing quantitative discipline with contextual reasoning.
    \item \textbf{Comprehensive Cross-Market Validation.} Across US and A-share benchmarks, dual LLM backbones, held-out splits, paired-bootstrap and cost-tier tests ($0.10\%$--$0.30\%$), and stress tests (15-day horizons, distractor noise, reprints, and full entity de-identification), FBPA delivers consistent risk-adjusted net returns across markets.
\end{itemize}

\section{Related Work}

\paragraph{LLM Agents for Quantitative Trading.}
Early systematic trading spanned direct reinforcement learning under transaction costs \cite{moody2001learning} and neural event-driven forecasting from financial news and social media \cite{ding2015deep,xu2018stock}. Recent work shifts toward autonomous LLM agents: single-agent systems like FinMem \cite{yu2024finmem} and FinAgent \cite{zhang2024finagent} employ layered memory and multimodal profit-and-loss reflection, while multi-agent frameworks---TradingGPT \cite{li2023tradinggpt}, FINCON \cite{yu2024fincon}, TradingAgents \cite{xiao2024tradingagents}, MarketSenseAI~2.0 \cite{fatouros2025marketsenseai}, and Trading-R1 \cite{xiao2025tradingr1}---coordinate specialized roles and bull-bear debates. However, they largely fuse heterogeneous signals through qualitative text summaries or debates, without explicitly calibrating claim veracity or aligning crowd belief with market-implied pricing on a unified numerical scale across days.

\paragraph{Financial Rumors, Echo Chambers, and Event Pricing.}
Empirical finance shows that online stock forums \cite{antweiler2004all}, investor echo chambers \cite{cookson2023echo}, and sensational or fraudulent news \cite{ahern2015rumor,clarke2021fake} distort retail trading and trigger transient mispricing, with event-study methodology \cite{mackinlay1997event} quantifying abnormal returns. In NLP, rumor resolution \cite{zubiaga2018detection} and financial fact-checking benchmarks such as Fin-Fact \cite{rangapur2025finfact} assess claim veracity, while generative agent simulations \cite{zhang2024stockagent,yang2025twinmarket,piao2026marketsim} model retail contagion synthetically. Yet verification benchmarks remain decoupled from sequential trading, and simulators focus on forward behavioral modeling. FBPA instead embeds echo-suppressed veracity estimation directly into causal multi-day trading while retaining social consensus to quantify hype and mispricing gaps.

\paragraph{LLM Confidence Grounding and Structured Decision Control.}
Because LLMs frequently produce overconfident verbalized probability estimates \cite{tian2023just,xiong2024can}, relying on free-text confidence is risky in cost-sensitive trading. Prior work addresses reliability in neural models and language agents through post-hoc calibration \cite{guo2017calibration}, conformal prediction \cite{angelopoulos2023conformal}, and conformal risk control for text generation \cite{quach2024conformal} and factuality \cite{mohri2024language}. Rather than relying on verbalized LLM confidence or confining statistical control to open-ended generation, FBPA grounds 3-month event corroboration probabilities with an architecture-agnostic supervised estimator over parsed claim and textual features, coupling Portfolio Manager targeted auditing with an asymmetric friction-aware execution policy.

\section{System Model}
\label{sec:system_model}

\paragraph{Event-Driven Sequential Scope.}
We model event-driven trading as an independent \emph{stock--event} sequential episode. Centered on a news item or rumor concerning a listed firm, the system tracks the target stock over a discrete horizon $t \in \{1, \dots, T\}$, issuing directional forecasts and dynamically adjusting positions (buy, hold, scale, or sell). Each instance is solved independently without cross-stock capital allocation or portfolio optimization.

\paragraph{Causal Observation and Historical Feedback.}
At step $t$, the system observes a causal snapshot $S_t = (\mathcal{O}_{\le t}, \mathcal{H}_{<t})$. External inputs $\mathcal{O}_{\le t}$ include public news and interim updates, visible investor posts, target stock price--volume history, and broader market index data up to $t$. Internal historical feedback $\mathcal{H}_{<t}$ exposes prior forecasts, executed actions, current holdings and cash, and realized market outcomes up to $t-1$, enabling dynamic revision (scaling, profit-taking, or stop-loss) as earlier theses play out. Under a \emph{no-look-ahead} rule, any news, clarifications, or prices after $t$ are masked from $S_t$ and revealed sequentially.

\paragraph{Execution and One-Sided Transaction Cost.}
At step $t$, the system outputs a long-only target position weight $w_t \in [0, 1]$ ($w_0 = 0$), where $w_t = w_{t-1}$ represents waiting or holding. Orders execute at the next realistic executable price rather than the observed close. Any position change $|w_t - w_{t-1}| > 0$ incurs a one-sided fee $c > 0$, yielding the single-step net return:
\begin{equation}
    r_t^{\text{net}} = w_t \cdot r_{t+1} - c \cdot |w_t - w_{t-1}|,
    \label{eq:step_net_return}
\end{equation}
where $r_{t+1}$ is the stock's realized return over the next executable interval. Since every reallocation incurs friction $c$, excessive turnover under uncertain signals erodes wealth, making disciplined restraint ($w_t = w_{t-1}$) economically consequential.

\paragraph{Dual Horizon Objective.}
Across $t = 1, \dots, T$, the system couples accurate step-wise directional forecasting with dynamic timing to maximize cumulative net return under friction $c$ and downside risk:
\begin{equation}
    R_{\text{cum}} = \prod_{t=1}^{T} \big(1 + r_t^{\text{net}}\big) - 1.
    \label{eq:cum_net_return}
\end{equation}
As evolving event streams entangle early misjudgments, echoed hype, and premature price reactions, static predictors break down; Section~\ref{sec:method} introduces our cognitively decoupled framework to solve this sequential event-driven trading problem.

\section{Methodology}
\label{sec:method}

To solve the sequential trading problem in Section~\ref{sec:system_model}, we present \textbf{FBPA}, a hybrid multi-agent framework pairing LLM semantic reasoning with supervised event-probability estimation and friction-aware execution across causal snapshots.

\begin{figure*}[t]
    \centering
    \includegraphics[width=\textwidth]{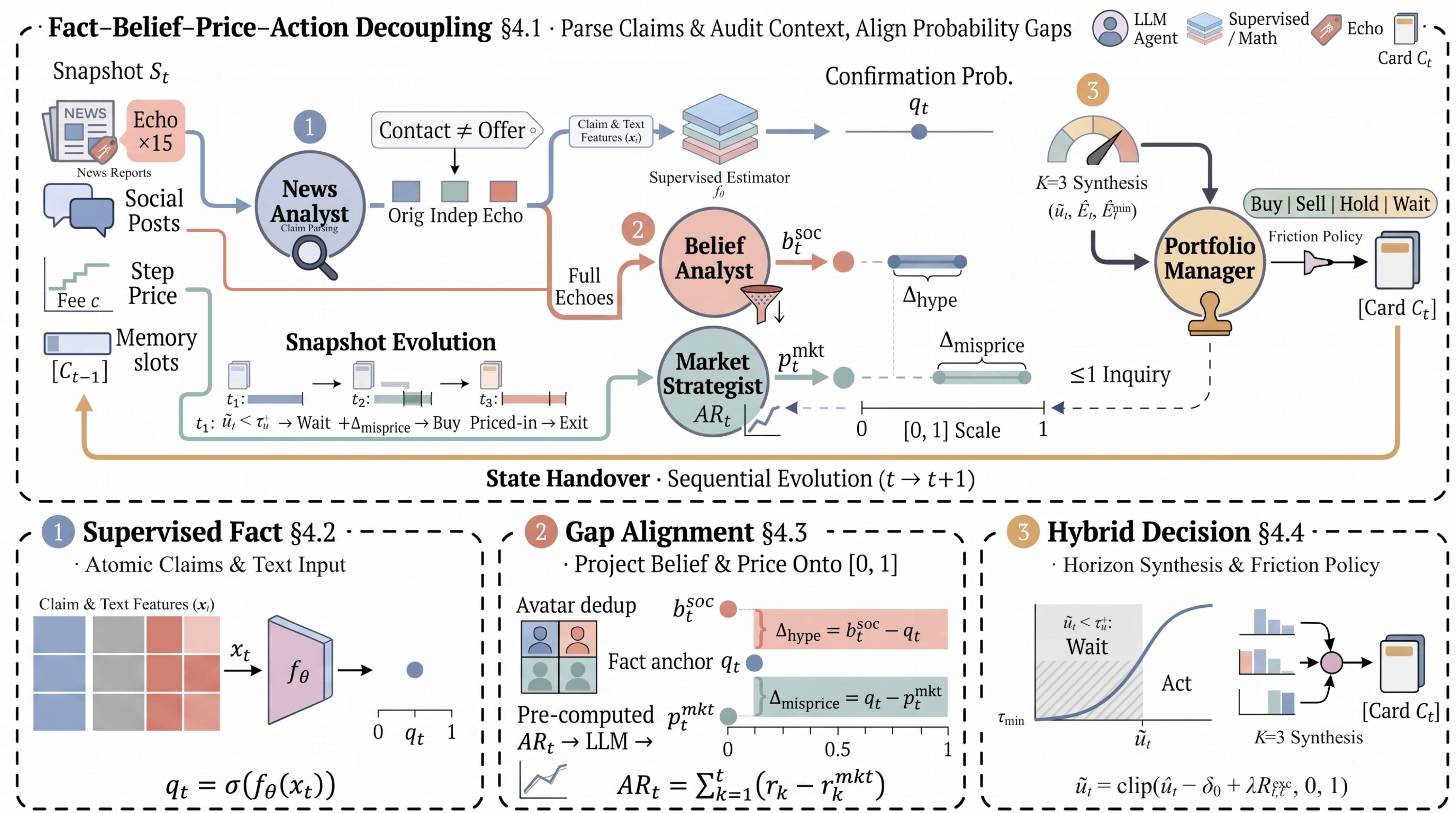}
    \caption{Overview of the \textbf{FBPA} framework. At each causal snapshot $S_t$, the pipeline estimates 3-month event corroboration probabilities across text evidence ($q_t$, \S\ref{sec:fact_layer}), social belief ($b_t^{\text{soc}}$), and market pricing ($p_t^{\text{mkt}}$, \S\ref{sec:gap_layer}) to expose probability gaps, which the Action Layer (\S\ref{sec:action_layer}) audits and translates into short-horizon return forecasts and hysteretic friction-aware trades via versioned decision cards $C_t$.}
    \label{fig:method}
\end{figure*}

\subsection{Overview}
\label{sec:overview}

Prompting LLMs directly on daily news often fails because raw text entangles unverified claims, syndicated repetition, and priced-in expectations while ignoring trading fees. FBPA addresses this by decoupling reasoning into four layers---Fact, Belief, Price, and Action---anchored around a shared binary event proposition $Y \in \{0,1\}$, defined as whether the focal reported claim receives verifiable official or authoritative corroboration within the subsequent 3-month horizon.

Figure~\ref{fig:method} traces the loop at step $t$. Given causal snapshot $S_t$ and prior card $C_{t-1}$, the \emph{Fact} (\S\ref{sec:fact_layer}), \emph{Belief}, and \emph{Price} (\S\ref{sec:gap_layer}) layers estimate the probability of $Y=1$ (3-month event corroboration) conditioned on textual report features ($q_t$), deduplicated social discourse ($b_t^{\text{soc}}$), and market price action ($p_t^{\text{mkt}}$). Because all three quantities target the same 3-month proposition, contrasting them yields semantically aligned hype and mispricing probability gaps. In the \emph{Action Layer} (\S\ref{sec:action_layer}), the Portfolio Manager audits these 3-month event signals and contextual anomalies to forecast short-horizon ($D_T$) stock return upside, which an asymmetric hysteretic policy maps into target weights $w_t$ and updated decision card $C_t$ across steps.

\subsection{Fact Layer}
\label{sec:fact_layer}

The Fact Layer estimates the probability $P(Y=1 \mid S_t^{\text{news}})$ that a reported event claim receives verifiable official or authoritative corroboration within 3 months, distinguishing observable corroboration from unobservable absolute truth. Because financial news blends speculation, unverified reports, and syndicated reprints, a \emph{News Analyst} LLM first parses incoming articles into checkable atomic claims---for example, separating ``exploratory talks'' from a ``formal acquisition bid''---and tags source roles across original reporting, repeated coverage, independent corroboration, and official statements.

To obtain a calibrated corroboration anchor rather than relying on verbalized LLM confidence, we construct a textual feature vector $\mathbf{x}_t$ from the parsed event claims and original report text (capturing linguistic cues such as source framing, hedging, and claim specificity). An architecture-agnostic supervised estimator $f_\theta$ (such as an MLP) then predicts the 3-month corroboration probability:
\begin{equation}
    q_t = \sigma\!\big(f_\theta(\mathbf{x}_t)\big),
    \label{eq:fact_prob}
\end{equation}
where $\sigma(\cdot)$ is the sigmoid function. The estimator $f_\theta$ uses parsed claim and report text features without price or market inputs, and is fitted on market-specific splits with per-stock and event-level separation across model backbones (Section~\ref{sec:experiments}). Computed on the focal report at $D_0$ and updated when new substantive claim reports arrive, $q_t$ remains stable across syndicated reprints while repeated coverage flows downstream to reflect ongoing market attention across days.

\subsection{Belief and Price Layer}
\label{sec:gap_layer}

To expose informational mismatches, this layer estimates crowd-perceived and market-implied subjective probabilities of the exact same 3-month corroboration proposition $Y=1$ on $[0,1]$. Because raw social feeds are easily skewed by bots and spam, the \emph{Belief Analyst} extracts post-level event stances, deduplicates by anonymized user account, and down-weights repetitive posts to estimate the crowd-perceived 3-month corroboration probability $b_t^{\text{soc}} \in [0,1]$, while reviewing sampled bullish and bearish posts to diagnose disagreement, FOMO chasing, or retail panic dynamics.

In parallel, the \emph{Market Strategist} runs as a training-free LLM module supplied with deterministic price--volume indicators, recent return profiles, and cumulative benchmark-adjusted abnormal return:
\begin{equation}
    AR_t = \sum_{k=1}^{t} \big(r_k - r_k^{\text{mkt}}\big),
    \label{eq:abnormal_return}
\end{equation}
where $r_k$ and $r_k^{\text{mkt}}$ denote the realized step-$k$ returns of the target stock and market index. Grounded in these analytics and company fundamentals, the strategist estimates the market-implied 3-month corroboration probability $p_t^{\text{mkt}} \in [0,1]$, reflecting the extent to which current equity pricing already discounts verifiable corroboration within 3 months. Across proposition $Y$, $q_t$ provides a supervised statistical anchor (Table~\ref{tab:estimator_ablation}), whereas $b_t^{\text{soc}}$ and $p_t^{\text{mkt}}$ summarize crowd and market expectations that reflect both perceived event likelihood and valuation sentiment. Comparing them against $q_t$ defines two cross-source divergence signals:
\begin{equation}
    \Delta_{\text{hype}} = b_t^{\text{soc}} - q_t, \qquad \Delta_{\text{misprice}} = q_t - p_t^{\text{mkt}}.
    \label{eq:dual_gaps}
\end{equation}
These signals guide managerial review: a large positive $\Delta_{\text{hype}}$ indicates crowd enthusiasm exceeding text corroboration, while $\Delta_{\text{misprice}} \le 0$ suggests favorable expectations are already reflected in price.

\subsection{Action Layer}
\label{sec:action_layer}

A high 3-month corroboration probability $q_t$ does not guarantee positive $T$-day stock returns when a catalyst is long-dated, priced in ($\Delta_{\text{misprice}} \le 0$), or outweighed by macro headwinds. The Action Layer bridges 3-month corroboration probabilities and short-horizon execution in two stages.

\paragraph{Managerial Audit and Short-Horizon Synthesis.}
At step $t$, the \emph{Portfolio Manager} LLM audits $(q_t, b_t^{\text{soc}}, p_t^{\text{mkt}}, \Delta_{\text{hype}}, \Delta_{\text{misprice}})$ alongside prior card $C_{t-1}$, running at most one round of targeted inquiry grounded in $S_t$ when cross-layer conflicts or timestamp ambiguities appear. Conditioned on the audited evidence, the manager conducts $K$ independent evaluations of the remaining episode horizon (from step $(t+1)$'s executable open to the fixed horizon settlement close $D_T$), yielding short-term stock-upside probabilities and expected returns $\{(u_t^{(k)}, E_t^{(k)})\}_{k=1}^{K}$. To curb sampling variance and enforce tail caution, we extract medians $\hat{u}_t = \operatorname{median}_k u_t^{(k)}$ and $\hat{E}_t = \operatorname{median}_k E_t^{(k)}$ alongside the worst-case bound $\hat{E}_t^{\min} = \min_k E_t^{(k)}$, and calibrate $\hat{u}_t$ with trailing $\ell$-day benchmark-excess return $R_{t,\ell}^{\text{exc}} = R_{t,\ell}^{\text{stk}} - R_{t,\ell}^{\text{mkt}}$:
\begin{equation}
    \tilde{u}_t = \operatorname{clip}\!\Big(\hat{u}_t - \delta_0 + \lambda R_{t,\ell}^{\text{exc}},\, 0,\, 1\Big),
    \label{eq:prob_calib}
\end{equation}
where $\delta_0 \ge 0$ is a conservative shrinkage offset and $\lambda \ge 0$ controls relative-momentum sensitivity.

\paragraph{Asymmetric Hysteretic Execution Policy.}
Under one-sided fee $c$ and mark-to-market weight $w_{t-1}^{\text{mtm}}$, a cost-aware policy maps $(\tilde{u}_t, \hat{E}_t, \hat{E}_t^{\min})$ into discrete actions $a_t \in \{\texttt{Buy}, \texttt{Hold}, \texttt{Sell}, \texttt{Wait}\}$: (i) \textbf{Entry/Scaling (\texttt{Buy})} requires joint clearance of $\tilde{u}_t \ge \tau_u^+$, $\hat{E}_t > \tau_E^+$, and worst-case floor $\hat{E}_t^{\min} > \tau_{\min}$ (anchored near round-trip cost $2c$), setting tiered target weight $w_t^* \in \{w_{\text{base}}, w_{\text{high}}\}$ (switching at $\tau_u^{\text{high}}$) and topping up only positive shortfalls ($w_t^* > w_{t-1}^{\text{mtm}}$) floored to whole market lots without partial trimming; (ii) \textbf{Hysteretic Exit (\texttt{Sell})} fully liquidates active holdings ($w_t = 0$) only when $\tilde{u}_t < \tau_u^-$ or $\hat{E}_t < -\tau_E^-$ ($\tau_u^- < \tau_u^+$, scaling with one-sided exit fee $c$); and (iii) \textbf{Preservation (\texttt{Hold}/\texttt{Wait})} retains existing shares at zero fee otherwise. Finally, all signals, forecasts, weight $w_t$, and audit rationales $\mathcal{R}_t$ update the decision card:
\begin{equation}
    \resizebox{0.87\linewidth}{!}{$\displaystyle C_t = \big(q_t,\, b_t^{\text{soc}},\, p_t^{\text{mkt}},\, \Delta_{\text{hype}},\, \Delta_{\text{misprice}},\, \tilde{u}_t,\, \hat{E}_t,\, w_t,\, \mathcal{R}_t\big),$}
    \label{eq:decision_card}
\end{equation}
passing structured state memory to step $t+1$.

\begin{table*}[t]
\centering
\footnotesize
\setlength{\tabcolsep}{2.1pt}
\renewcommand{\arraystretch}{1.16}
\begin{tabular}{@{}lcccccc c cccccc@{}}
\toprule
\multirow{2}{*}{\textbf{Method}} & \multicolumn{6}{c}{\textbf{US200 ($N=200$)}} & & \multicolumn{6}{c}{\textbf{CN100 ($N=100$)}} \\
\cmidrule(lr){2-7} \cmidrule(l){9-14}
 & \textbf{Ret.$\uparrow$} & \textbf{SR$\uparrow$} & \textbf{Cov.} & \textbf{Win$\uparrow$} & \textbf{Act.$\uparrow$} & \textbf{MDD$\downarrow$} & & \textbf{Ret.$\uparrow$} & \textbf{SR$\uparrow$} & \textbf{Cov.} & \textbf{Win$\uparrow$} & \textbf{Act.$\uparrow$} & \textbf{MDD$\downarrow$} \\
\midrule
\multicolumn{14}{@{}l}{\textit{Quantitative Baselines (Backbone-Agnostic)}} \\
Buy-and-Hold & $+0.1224$ & $0.0279$ & $100.0$ & $52.00$ & $+0.1224$ & $2.7163$ & & $+0.1303$ & $0.0235$ & $100.0$ & $51.00$ & $+0.1303$ & $4.2072$ \\
1/20-Day MA & $+0.0748$ & $0.0617$ & $70.5$ & $48.23$ & $+0.1061$ & $0.5625$ & & $+0.0484$ & $0.0420$ & $43.0$ & $39.53$ & $+0.1126$ & $0.4804$ \\
Mean--Variance & $+0.0031$ & $0.0029$ & $61.0$ & $49.18$ & $+0.0051$ & $0.4633$ & & $+0.1132$ & $0.1200$ & $31.0$ & $48.39$ & $+0.3652$ & $0.3448$ \\
RRL & $+0.0214$ & $0.0244$ & $96.0$ & $52.08$ & $+0.0223$ & $0.5358$ & & $-0.0057$ & $-0.0090$ & $54.0$ & $46.30$ & $-0.0106$ & $0.3595$ \\
\midrule
\multicolumn{14}{@{}l}{\textit{Backbone: DeepSeek-v4.1-flash}} \\
FinMem & $+0.1994$ & $0.0987$ & $51.5$ & $53.40$ & $+0.3872$ & $0.3431$ & & $+0.0304$ & $0.0261$ & $38.0$ & $52.63$ & $+0.0800$ & $0.4247$ \\
FinAgent & $+0.0525$ & $0.1186$ & $36.0$ & $52.78$ & $+0.1458$ & $0.1241$ & & $-0.0278$ & $-0.0713$ & $21.0$ & $47.62$ & $-0.1324$ & $0.1303$ \\
TradingAgents & $+0.1530$ & $0.0570$ & $27.5$ & $52.73$ & $+0.5563$ & $0.2594$ & & $+0.0680$ & $0.0758$ & $22.0$ & $40.91$ & $+0.3089$ & $0.2110$ \\
\rowcolor{gray!12}
\textbf{FBPA (Ours)} & $\mathbf{+0.4591}$ & $\mathbf{0.3454}$ & $53.0$ & $\mathbf{68.87}$ & $\mathbf{+0.8663}$ & $0.3182$ & & $\mathbf{+0.4593}$ & $\mathbf{0.3078}$ & $44.0$ & $\mathbf{75.00}$ & $\mathbf{+1.0440}$ & $0.4561$ \\
\midrule
\multicolumn{14}{@{}l}{\textit{Backbone: GPT-5.2}} \\
FinMem & $+0.1445$ & $0.0368$ & $55.0$ & $51.82$ & $+0.2627$ & $0.4979$ & & $+0.0177$ & $0.0165$ & $32.0$ & $56.25$ & $+0.0555$ & $0.3525$ \\
FinAgent & $-0.0034$ & $-0.0055$ & $82.5$ & $47.27$ & $-0.0041$ & $0.3386$ & & $-0.0256$ & $-0.0359$ & $79.0$ & $37.97$ & $-0.0324$ & $0.3941$ \\
TradingAgents & $-0.0246$ & $-0.0158$ & $91.5$ & $50.27$ & $-0.0269$ & $0.9064$ & & $+0.0489$ & $0.0266$ & $85.0$ & $42.35$ & $+0.0575$ & $1.0324$ \\
\rowcolor{gray!12}
\textbf{FBPA (Ours)} & $\mathbf{+0.3703}$ & $\mathbf{0.2141}$ & $46.0$ & $\mathbf{61.96}$ & $\mathbf{+0.8050}$ & $0.4543$ & & $\mathbf{+0.4267}$ & $\mathbf{0.3055}$ & $44.0$ & $\mathbf{77.27}$ & $\mathbf{+0.9698}$ & $0.4121$ \\
\bottomrule
\end{tabular}
\caption{Main trading results on \textbf{US200} (left) and \textbf{CN100} (right) under $0.1\%$ one-sided fees over a 5-day horizon. All metrics except event-level Sharpe ratio (\textbf{SR}) are reported in percentages (\%). \textbf{Ret.}: 5-day average net return; \textbf{Cov.}: traded coverage; \textbf{Win}: win rate on traded cases; \textbf{Act.}: average net return on traded cases; \textbf{MDD}: average maximum drawdown. Best return, Sharpe, and trade-quality metrics per backbone tier are in \textbf{bold}.}
\label{tab:main_results}
\end{table*}

\section{Experiments}
\label{sec:experiments}

We evaluate \textbf{FBPA} across US and Chinese A-share markets to answer three research questions:
\noindent\textbf{Q1 (Effectiveness):} Does FBPA outperform baselines across markets and backbones (\S\ref{sec:main_results})?\\
\textbf{Q2 (Mechanisms):} How do hybrid decoupling, roles, estimator $f_\theta$, and input context drive returns and discipline (\S\ref{sec:ablation})?\\
\textbf{Q3 (Robustness):} Do gains persist over longer horizons while resisting distractor noise, reprints, and entity memorization (\S\ref{sec:robustness})?
\subsection{Experimental Setup}
\label{sec:setup}

\paragraph{Datasets and Annotation.}
We compile 2,926 stock--event pairs across 1,000 unique stocks from CMIN-US, CMIN-CN \cite{luo2023causality}, StockNet \cite{xu2018stock}, and WRDS~\cite{wrds}. Binary labels $Y \in \{0,1\}$ indicate whether the focal reported claim receives verifiable official or authoritative corroboration within 3 months, jointly annotated by DeepSeek-v4.1-flash and GPT-5.2 ($99.83\%$ raw agreement across $2{,}921/2{,}926$ pairs, with 5 disagreements adjudicated by the authors). For the text-only estimator $f_\theta$, pairs are split by market with event-level grouping and per-stock separation into 2,557 training and 369 held-out test pairs (US: 1,700/269; CN: 857/100); trading is evaluated on the US200 and CN100 benchmarks.

\paragraph{Baselines.}
We compare FBPA against seven baselines: four quantitative strategies---Buy-and-Hold, 1/20-day Moving Average, Historical Mean--Variance, and RRL \cite{moody2001learning}---and three LLM trading agents---FinMem \cite{yu2024finmem}, FinAgent \cite{zhang2024finagent}, and TradingAgents \cite{xiao2024tradingagents}.

\paragraph{Implementation and Metrics.}
Our main experiments use DeepSeek-v4.1-flash (also validated on GPT-5.2) and instantiate $f_\theta$ with a 3-seed MLP. Under a $0.1\%$ one-sided fee over a 5-day horizon with next-open execution, we report average net return, event-level Sharpe ratio, coverage, win rate, maximum drawdown (MDD), and Day-0 accuracy. Full implementation details appear in Appendix~\ref{app:setup}.

\subsection{Main Results (Q1)}
\label{sec:main_results}

Table~\ref{tab:main_results} compares \textbf{FBPA} against seven baselines across US200 and CN100 under $0.1\%$ one-sided fees. On \textbf{US200} with DeepSeek-v4.1-flash, FBPA achieves the highest 5-day average net return ($+0.4591\%$) and event-level Sharpe ratio ($0.3454$), beating the strongest LLM baseline (FinMem, $+0.1994\%$, Sharpe $0.0987$) by $+0.2597$~pp while nearly tripling the top baseline Sharpe (FinAgent, $0.1186$). In particular, FBPA trades selectively ($53.0\%$ coverage) yet attains a $68.87\%$ win rate and $+0.8663\%$ conditional return, curbing average MDD to $0.3182\%$ versus $2.7163\%$ for passive Buy-and-Hold across episodes.

Under \textbf{GPT-5.2}, unconstrained LLM baselines suffer severe over-trading and fee erosion on US200---FinAgent ($82.5\%$ coverage) and TradingAgents ($91.5\%$) both turn negative---whereas FBPA maintains disciplined restraint ($46.0\%$ coverage) and achieves $+0.3703\%$ net return ($0.2141$ Sharpe). These advantages transfer directly to \textbf{CN100} under T+1 and 100-share lot rules, where FBPA reaches $+0.4593\%$ ($0.3078$ Sharpe, $75.00\%$ win rate) on DeepSeek and $+0.4267\%$ ($0.3055$ Sharpe, $77.27\%$ win rate) on GPT-5.2. On the held-out US100-OOS split (Appendix~\ref{app:oos}), where passive Buy-and-Hold reaches $+0.4555\%$, FBPA attains $+0.5491\%$ on DeepSeek ($0.3728$ Sharpe, $3.8\times$ Buy-and-Hold at one-tenth its MDD, and $+0.2163$~pp above FinMem) and $+0.4576\%$ on GPT-5.2. Stock-clustered paired bootstrap tests (Appendix~\ref{app:sig_fee}) show positive $95\%$ return-difference CIs over all six active baselines ($p \le 0.0301$; BH-FDR $q < 0.05$). Relative to Buy-and-Hold---whose full-exposure variance yields $95\%$ return-difference CIs spanning zero---FBPA achieves $7.7\times$--$13.1\times$ higher Sharpe ratios, exceeds an exposure-matched $50\%$ Buy-and-Hold benchmark ($+0.0612\%$ on US200; $+0.0652\%$ on CN100) by $+0.31$--$+0.39$~pp at roughly one-quarter its MDD, and maintains $+0.3200\%$ to $+0.4148\%$ net returns across $0.10\%$--$0.30\%$ one-sided fee tiers on both benchmarks.

\subsection{Ablation and Mechanism Analysis (Q2)}
\label{sec:ablation}

\begin{table}[t]
\centering
\footnotesize
\setlength{\tabcolsep}{3.0pt}
\renewcommand{\arraystretch}{1.15}
\begin{tabular}{@{}lccccc@{}}
\toprule
\textbf{Paradigm} & \textbf{Ret.$\uparrow$} & \textbf{SR$\uparrow$} & \textbf{Cov.} & \textbf{Win$\uparrow$} & \textbf{MDD$\downarrow$} \\
\midrule
\rowcolor{gray!12}
\textbf{FBPA (Full)} & $\mathbf{+0.3692}$ & $\mathbf{0.3159}$ & $55$ & $\mathbf{67.27}$ & $0.3794$ \\
Pure Text (M7) & $+0.3463$ & $0.2694$ & $80$ & $58.75$ & $0.5400$ \\
Fixed Rules (M8) & $+0.0533$ & $0.0875$ & $12$ & $66.67$ & $\mathbf{0.1308}$ \\
Single-Agent & $+0.0668$ & $0.0944$ & $77$ & $54.55$ & $0.3650$ \\
\bottomrule
\end{tabular}
\caption{Paradigm ablation on US100 (DeepSeek-v4.1-flash). All metrics except event-level Sharpe ratio (\textbf{SR}) are reported in percentages (\%).}
\label{tab:paradigm_ablation}
\end{table}

\begin{table}[t]
\centering
\footnotesize
\setlength{\tabcolsep}{2.5pt}
\renewcommand{\arraystretch}{1.15}
\begin{tabular}{@{}lccccc@{}}
\toprule
\textbf{Component} & \textbf{Ret.$\uparrow$} & \textbf{SR$\uparrow$} & \textbf{Cov.} & \textbf{Win$\uparrow$} & \textbf{MDD$\downarrow$} \\
\midrule
\rowcolor{gray!12}
\textbf{FBPA (Full)} & $\mathbf{+0.3692}$ & $\mathbf{0.3159}$ & $55$ & $\mathbf{67.27}$ & $0.3794$ \\
w/o Manager & $+0.1054$ & $0.1204$ & $56$ & $53.57$ & $\mathbf{0.3515}$ \\
w/o News Analyst & $+0.2762$ & $0.2171$ & $93$ & $56.99$ & $0.4093$ \\
w/o Strategist & $+0.3033$ & $0.2545$ & $94$ & $61.70$ & $0.4277$ \\
w/o Estimator $f_\theta$ & $+0.3205$ & $0.2766$ & $92$ & $57.61$ & $0.5758$ \\
\bottomrule
\end{tabular}
\caption{Component ablation on US100 (DeepSeek-v4.1-flash). All metrics except event-level Sharpe ratio (\textbf{SR}) are reported in percentages (\%).}
\label{tab:component_ablation}
\end{table}

\paragraph{Hybrid Paradigm Necessity.}
Table~\ref{tab:paradigm_ablation} shows on US100 that neither pure text nor fixed rules suffice. Removing numerical alignment and the friction-aware policy (\textit{Pure Text}, M7) raises coverage ($55\% \to 80\%$) and trades ($84 \to 140$, $+66.7\%$), lowering win rate ($58.75\%$), conditional return ($+0.4329\%$ vs.\ $+0.6712\%$), MDD ($0.5400\%$), and Sharpe ($0.2694$). Removing LLM reasoning (\textit{Fixed Rules}, M8) cuts coverage to $12\%$ and return to $+0.0533\%$ (profit--loss ratio $1.015$ vs.\ $1.781$). A \textit{Single-Agent} collapses return to $+0.0668\%$ ($77\%$ coverage, $0.0944$ Sharpe), highlighting the benefit of hybrid numerical--semantic decoupling.

\begin{table}[t]
\centering
\footnotesize
\setlength{\tabcolsep}{2.8pt}
\renewcommand{\arraystretch}{1.15}
\begin{tabular}{@{}lccccc@{}}
\toprule
\textbf{Estimator $f_\theta$} & \textbf{Ret.$\uparrow$} & \textbf{Cov.} & \textbf{Win$\uparrow$} & \textbf{MDD$\downarrow$} & \textbf{Brier$\downarrow$} \\
\midrule
\rowcolor{gray!12}
\textbf{MLP (Ours)} & $\mathbf{+0.3692}$ & $55$ & $\mathbf{67.27}$ & $\mathbf{0.3794}$ & $\mathbf{0.1052}$ \\
LogReg (LR) & $+0.2447$ & $71$ & $64.79$ & $0.4053$ & $0.1213$ \\
SVM & $+0.2110$ & $93$ & $59.14$ & $0.6411$ & $0.1178$ \\
Frozen MiniLM & $+0.2392$ & $92$ & $60.87$ & $0.4200$ & $0.1393$ \\
Fixed $0.5$ & $+0.2717$ & $93$ & $53.76$ & $0.4216$ & $0.2500$ \\
\bottomrule
\end{tabular}
\caption{Estimator $f_\theta$ instantiation on US100 (DeepSeek-v4.1-flash). Metrics except US100 \textbf{Brier} score are in percentages (\%).}
\label{tab:estimator_ablation}
\end{table}

\begin{figure*}[t]
\centering
\includegraphics[width=\textwidth]{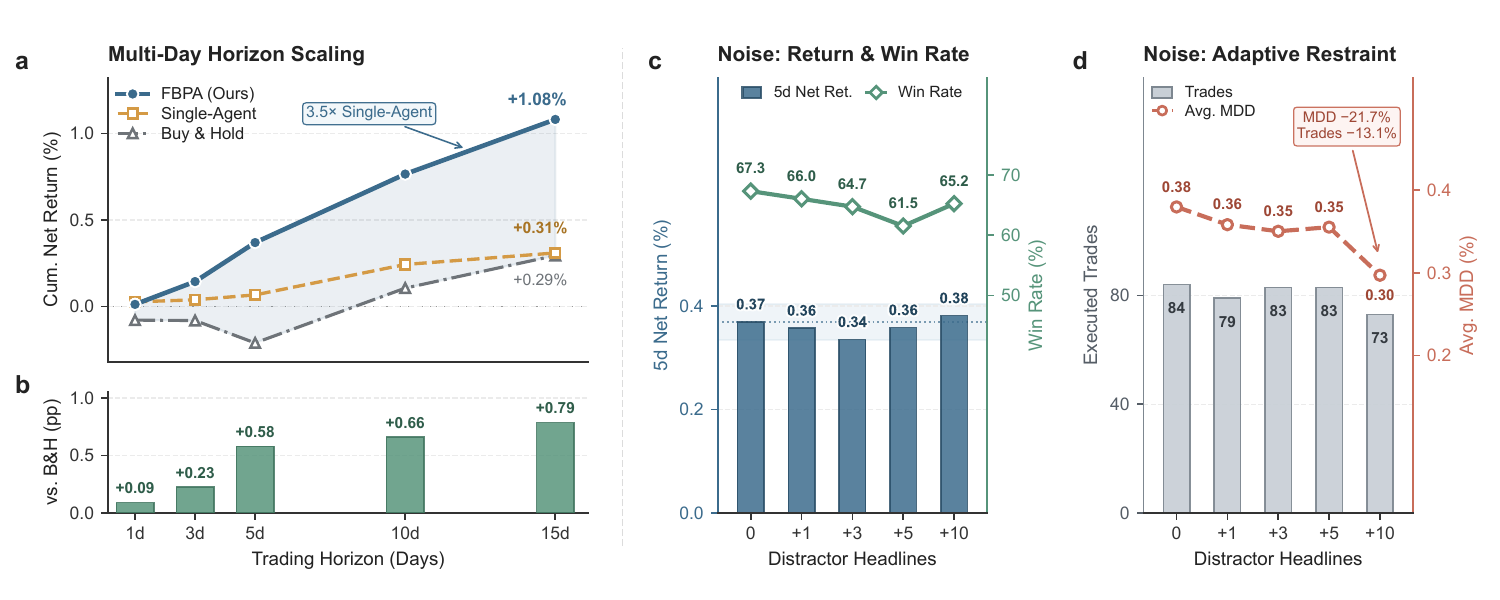}
\caption{Extended-horizon scaling (\textbf{a}--\textbf{b}) and cross-stock distractor noise stress tests (\textbf{c}--\textbf{d}) on US100 (DeepSeek-v4.1-flash). \textbf{a}, Cumulative net returns over 1--15 trading days. \textbf{b}, Excess return (pp) of FBPA over Buy-and-Hold. \textbf{c}, 5-day net return and traded win rate under $0$ to $+10$ distractor headlines. \textbf{d}, Total executed trades and average maximum drawdown across noise levels.}
\label{fig:horizon_noise}
\end{figure*}

\paragraph{Role and Estimator Contributions.}
Under identical execution thresholds and position caps, Table~\ref{tab:component_ablation} isolates each module on US100. Replacing the \textit{Portfolio Manager} with naive three-analyst voting causes the steepest drop---cutting return ($+0.3692\% \to +0.1054\%$), Sharpe ($0.3159 \to 0.1204$), win rate ($53.57\%$), and conditional return ($+0.1882\%$) at $56\%$ coverage---showing the value of centralized auditing, inquiry, and horizon synthesis. Dropping any upstream module (\textit{News Analyst}, \textit{Market Strategist}, or $f_\theta$) triggers over-trading ($92\%$--$94\%$ coverage), cutting win rates by $5.57$--$10.28$~pp and halving conditional returns ($+0.2970\%$--$+0.3484\%$): removing \textit{News Analyst} hurts return and Sharpe most ($+0.2762\%$, $0.2171$), while dropping $f_\theta$ raises MDD by over $50\%$ to $0.5758\%$ on the US100 benchmark.

\paragraph{Supervised Estimator Choice.}
Table~\ref{tab:estimator_ablation} compares five $f_\theta$ instantiations on US100. Accuracy alone does not ensure trading gains: on the 369-case test split, SVM leads accuracy ($78.87\%$ vs.\ $76.06\%$ for MLP; both $87.0\%$ on US100), yet MLP yields the lowest US100 Brier score ($0.1052$ vs.\ $0.1178$ SVM, $0.1213$ LR). Because $q_t$ anchors probability gaps and horizon synthesis, better calibration governs entry discipline: MLP holds coverage to $55\%$ and leads return ($+0.3692\%$), win rate ($67.27\%$), conditional return ($+0.6712\%$), and MDD ($0.3794\%$). Conversely, LR ($71\%$ coverage) and SVM, Frozen MiniLM, or Fixed~$0.5$ ($92\%$--$93\%$) over-trade, cutting returns to $+0.2110\%$--$+0.2717\%$ and raising SVM MDD to $0.6411\%$.

\begin{table}[t]
\centering
\footnotesize
\setlength{\tabcolsep}{2.6pt}
\renewcommand{\arraystretch}{1.15}
\begin{tabular}{@{}lccccc@{}}
\toprule
\textbf{Input Context} & \textbf{Ret.$\uparrow$} & \textbf{Cov.} & \textbf{Win$\uparrow$} & \textbf{MDD$\downarrow$} & \textbf{D0$\uparrow$} \\
\midrule
\rowcolor{gray!12}
\textbf{Full (20d+Mkt)} & $\mathbf{+0.3692}$ & $55$ & $\mathbf{67.27}$ & $0.3794$ & $62$ \\
w/o News \& Score & $+0.2553$ & $79$ & $56.96$ & $0.3683$ & $59$ \\
5d History Only & $+0.3249$ & $79$ & $55.70$ & $0.3492$ & $62$ \\
10d History Only & $+0.3162$ & $81$ & $56.79$ & $0.3548$ & $\mathbf{64}$ \\
w/o Market & $+0.3234$ & $68$ & $57.35$ & $\mathbf{0.2499}$ & $62$ \\
\bottomrule
\end{tabular}
\caption{Multi-source input ablation on US100 (DeepSeek-v4.1-flash). All metrics are in percentages (\%); \textbf{D0} denotes Day-0 directional accuracy.}
\label{tab:input_ablation}
\end{table}
\paragraph{Multi-Source Input Context.}
Table~\ref{tab:input_ablation} ablates context on US100. Dropping news text and event scores cuts return by $0.1139$~pp to $+0.2553\%$ and D0 accuracy to $59\%$, while raising coverage ($55\% \to 79\%$) and cutting win rate over $10$~pp to $56.96\%$. Truncating 20-day history to 5 or 10 days weakens selectivity ($79\%$--$81\%$ coverage, $55.70\%$--$56.79\%$ win rate, $+0.3249\%$/$+0.3162\%$ return). Omitting market index context lowers net return to $+0.3234\%$ ($68\%$ coverage, $57.35\%$ win rate). While 10-day history yields higher Day-0 accuracy ($64\%$ vs.\ $62\%$) and omitting market context lowers MDD ($0.2499\%$), the full context achieves the highest 5-day net return and win rate.

\subsection{Horizon and Robustness Analysis (Q3)}
\label{sec:robustness}

\paragraph{Multi-Day Horizon Scaling.}
Figures~\ref{fig:horizon_noise}a--b track 1--15-day cumulative returns on US100. On Day~1, FBPA posts $+0.0121\%$---below Single-Agent ($+0.0266\%$) yet above Buy-and-Hold ($-0.0789\%$)---reflecting fee-aware restraint. As cards $C_t$ propagate, FBPA climbs to $+0.1439\%$ (3d), $+0.3692\%$ (5d), $+0.7649\%$ (10d), and $+1.0806\%$ (15d). By Day~15, FBPA reaches $3.5\times$ Single-Agent ($+0.3092\%$) and beats Buy-and-Hold ($+0.2942\%$) by $+0.7865$~pp, with excess return growing monotonically ($+0.0911 \to +0.2253 \to +0.5798 \to +0.6590 \to +0.7865$~pp), confirming that sequential handover compounds multi-day net returns.

\paragraph{Noise Resistance and Extended Stress Tests.}
Figures~\ref{fig:horizon_noise}c--d inject $1$--$10$ cross-stock distractors per US100 episode. Across dosages, 5-day net return stays within $+0.335\%$--$+0.381\%$ ($+0.381\%$ at $+10$) with win rate $>61.5\%$. The policy and Manager tighten selectivity---cutting Day-0 buys ($36 \to 28$), coverage ($55\% \to 46\%$), trades ($84 \to 73$, $-13.1\%$), and MDD ($0.379\% \to 0.297\%$, $-21.7\%$). Appendix~\ref{app:robustness} further shows reliability: reprints preserve returns ($+0.377\%$/$+0.354\%$, near the $+0.403\%$ Corroboration-Oracle); wrong-stock and delayed items are rarely cited ($4.0\%$/$0.0\%$); and full entity de-identification preserves return ($+0.3667\%$ vs.\ $+0.3692\%$, win rate $69.81\%$), showing low sensitivity to explicit entity identifiers.

\section{Conclusion}
\label{sec:conclusion}

We presented \textbf{FBPA}, an event-driven trading framework that decouples fact, belief, price, and action within a hybrid numerical--semantic architecture. By pairing a calibrated text-based event estimator with centralized LLM auditing and an asymmetric friction-aware execution policy, FBPA curbs the over-trading and fee erosion typical of unconstrained LLM agents. Across US200, held-out US100-OOS, and CN100 under $0.1\%$ fees and two LLM backbones, FBPA consistently outperforms quantitative and LLM-agent baselines in net return, Sharpe ratio, and win rate. Ablations confirm that numerical alignment and semantic oversight are jointly indispensable, while paired-bootstrap and fee-tier analyses ($0.10\%$--$0.30\%$) across both markets, alongside 15-day horizon, distractor-noise, reprint, and de-identification evaluations on US100, demonstrate consistent robustness. 

\clearpage
\section*{Limitations}
\label{sec:limitations}

While \textbf{FBPA} demonstrates consistent gains across US and Chinese A-share markets, two structural boundaries remain for future work. First, our evaluation operates at the level of independent single-equity event episodes rather than joint cross-sectional stock selection and multi-asset portfolio allocation. Scaling multi-agent reasoning to simultaneously ingest news and market states across hundreds of equities introduces context-capacity bottlenecks, cross-stock signal interference, and substantial inference overhead; integrating a lightweight cross-sectional screener with portfolio-level risk constraints is a natural extension. Additionally, $f_\theta$ is trained on static per-stock splits rather than rolling windows updated as 3-month corroboration labels mature. Second, FBPA is designed for daily-horizon event-driven trading using post-close snapshots and next-open execution under proportional transaction fees ($0.10\%$--$0.30\%$ in Appendix~\ref{app:sig_fee}), rather than intraday tick-level execution with live order-book market impact. Beyond the scarcity of aligned high-frequency news--tick datasets and live order-book slippage modeling, multi-agent LLM inference latency fundamentally limits sub-minute responsiveness. Finally, as documented in Appendix~\ref{app:inquiry}, LLM generation stochasticity introduces moderate run-to-run variance, motivating future work on deterministic distillation and latency-bounded real-time deployment pipelines.

\section*{Ethical Considerations}

This work is conducted for academic research on decision-making architectures under noisy financial signals and does not constitute financial or investment advice. Historical backtesting performance does not guarantee future profitability; deploying automated LLM-based trading agents in live markets entails substantial capital risk from unmodeled liquidity shocks, execution slippage, and model errors, and therefore requires rigorous human oversight and regulatory compliance. All datasets used in this study---CMIN \cite{luo2023causality}, StockNet \cite{xu2018stock}, and WRDS \cite{wrds}---comprise publicly disseminated financial news, social posts, and market records accessed in accordance with their respective academic licenses, without collecting private or personally identifiable user information; account-level social deduplication in the Belief Layer operates on anonymized user IDs.

\section*{Acknowledgements}
We used AI tools to assist with running experiments and to polish the
language of the manuscript for clarity and readability. The authors
take full responsibility for the experimental results, analyses, and
the final content of the paper.

\bibliography{custom}

\clearpage
\appendix

\section{Additional Evaluation}
\label{app:robustness}

This appendix presents five supplementary evaluations: (1) held-out evaluation on US100-OOS (\S\ref{app:oos}), (2) news propagation, cross-platform reprint, and delay stress tests (\S\ref{app:propagation}), (3) full entity de-identification against pretraining memorization (\S\ref{app:deid}), (4) targeted inquiry versus generic review audit protocols (\S\ref{app:inquiry}), and (5) stock-clustered paired bootstrap significance and transaction-cost sensitivity statistics (\S\ref{app:sig_fee}).

\subsection{Out-of-Sample Generalization}
\label{app:oos}

\begin{table*}[t]
\centering
\footnotesize
\setlength{\tabcolsep}{2.1pt}
\renewcommand{\arraystretch}{1.16}
\begin{tabular}{@{}lcccccc c cccccc@{}}
\toprule
\multirow{2}{*}{\textbf{Method}} & \multicolumn{6}{c}{\textbf{US100 (Development, $N=100$)}} & & \multicolumn{6}{c}{\textbf{US100-OOS (Held-Out, $N=100$)}} \\
\cmidrule(lr){2-7} \cmidrule(l){9-14}
 & \textbf{Ret.$\uparrow$} & \textbf{SR$\uparrow$} & \textbf{Cov.} & \textbf{Win$\uparrow$} & \textbf{Act.$\uparrow$} & \textbf{MDD$\downarrow$} & & \textbf{Ret.$\uparrow$} & \textbf{SR$\uparrow$} & \textbf{Cov.} & \textbf{Win$\uparrow$} & \textbf{Act.$\uparrow$} & \textbf{MDD$\downarrow$} \\
\midrule
\multicolumn{14}{@{}l}{\textit{Quantitative Baselines}} \\
Buy-and-Hold & $-0.2106$ & $-0.0513$ & $100.0$ & $56.00$ & $-0.2106$ & $2.8827$ & & $+0.4555$ & $0.0980$ & $100.0$ & $48.00$ & $+0.4555$ & $2.5499$ \\
1/20-Day MA & $+0.1246$ & $0.1068$ & $66.0$ & $57.58$ & $+0.1888$ & $0.5179$ & & $+0.0250$ & $0.0198$ & $75.0$ & $40.00$ & $+0.0333$ & $0.6071$ \\
Mean--Variance & $-0.0688$ & $-0.0692$ & $58.0$ & $53.45$ & $-0.1186$ & $0.4715$ & & $+0.0750$ & $0.0658$ & $64.0$ & $45.31$ & $+0.1172$ & $0.4551$ \\
RRL & $-0.0456$ & $-0.0546$ & $99.0$ & $55.56$ & $-0.0460$ & $0.5829$ & & $+0.0884$ & $0.0965$ & $93.0$ & $48.39$ & $+0.0951$ & $0.4887$ \\
\midrule
\multicolumn{14}{@{}l}{\textit{LLM Trading Agents (Backbone: DeepSeek-v4.1-flash)}} \\
FinMem & $+0.0660$ & $0.0782$ & $44.0$ & $59.09$ & $+0.1501$ & $0.3223$ & & $+0.3328$ & $0.1219$ & $59.0$ & $49.15$ & $+0.5641$ & $0.3639$ \\
FinAgent & $+0.0602$ & $0.1498$ & $37.0$ & $54.05$ & $+0.1627$ & $0.1156$ & & $+0.0448$ & $0.0930$ & $35.0$ & $51.43$ & $+0.1280$ & $0.1326$ \\
TradingAgents & $+0.0838$ & $0.1070$ & $23.0$ & $56.52$ & $+0.3645$ & $0.2009$ & & $+0.2222$ & $0.0597$ & $32.0$ & $50.00$ & $+0.6944$ & $0.3179$ \\
\rowcolor{gray!12}
\textbf{FBPA (Ours)} & $\mathbf{+0.3692}$ & $\mathbf{0.3159}$ & $55.0$ & $\mathbf{67.27}$ & $\mathbf{+0.6712}$ & $0.3794$ & & $\mathbf{+0.5491}$ & $\mathbf{0.3728}$ & $51.0$ & $\mathbf{70.59}$ & $\mathbf{+1.0767}$ & $0.2570$ \\
\bottomrule
\end{tabular}
\caption{Split-level comparison between the development batch (\textbf{US100}, left) and the held-out split (\textbf{US100-OOS}, right) under DeepSeek-v4.1-flash and $0.1\%$ one-sided fees. All metrics except event-level Sharpe ratio (\textbf{SR}) are in percentages (\%). Best return, Sharpe, and trade-quality metrics per split are in \textbf{bold}.}
\label{tab:oos_split}
\end{table*}

Table~\ref{tab:oos_split} decomposes the US200 benchmark into the development set (\textbf{US100}) and the held-out split (\textbf{US100-OOS}), evaluated with all prompts, $f_\theta$ weights, and policy thresholds frozen from development under per-stock and event-window isolation. Rather than suffering out-of-sample decay, \textbf{FBPA} strengthens across every core metric on US100-OOS: 5-day average net return rises from $+0.3692\%$ to $+0.5491\%$ ($+0.1799$~pp), event-level Sharpe ratio improves from $0.3159$ to $0.3728$, traded win rate reaches $70.59\%$ ($+1.0767\%$ conditional return on traded cases), and average maximum drawdown drops by $32.3\%$ from $0.3794\%$ to $0.2570\%$. Notably, although US100-OOS features a stronger upward drift for passive Buy-and-Hold ($+0.4555\%$ net return), FBPA still outperforms it by $+0.0936$~pp while achieving $3.8\times$ its Sharpe ratio ($0.3728$ vs.\ $0.0980$) at roughly one-tenth of its drawdown ($0.2570\%$ vs.\ $2.5499\%$). Compared against the strongest LLM baseline on US100-OOS (FinMem, $+0.3328\%$, Sharpe $0.1219$), FBPA leads by $+0.2163$~pp and triples its Sharpe ratio. Under GPT-5.2, FBPA records $+0.2830\%$ 5-day average net return on US100 ($0.2035$ Sharpe, $48.0\%$ coverage, $64.58\%$ win rate, $0.5403\%$ MDD) and $+0.4576\%$ on US100-OOS ($0.2271$ Sharpe, $44.0\%$ coverage, $59.09\%$ win rate, $0.3683\%$ MDD), averaging $+0.3703\%$ across US200.

\subsection{News Propagation, Reprints, and Stress}
\label{app:propagation}

\begin{table}[t]
\centering
\footnotesize
\setlength{\tabcolsep}{3.0pt}
\renewcommand{\arraystretch}{1.15}
\begin{tabular}{@{}lccccc@{}}
\toprule
\textbf{Condition} & \textbf{Ret.$\uparrow$} & \textbf{Cov.} & \textbf{Win$\uparrow$} & \textbf{MDD$\downarrow$} & \textbf{D0$\uparrow$} \\
\midrule
\rowcolor{gray!12}
\textbf{FBPA (Normal)} & $+0.369$ & $55$ & $\mathbf{67.3}$ & $0.379$ & $62.0$ \\
+ Platform A Reprint & $+0.377$ & $49$ & $65.3$ & $0.331$ & $57.0$ \\
+ Platform B Reprint & $+0.354$ & $49$ & $61.2$ & $0.307$ & $\mathbf{63.0}$ \\
\midrule
\textit{Oracle (GT Label)} & $\mathbf{+0.403}$ & $48$ & $66.7$ & $\mathbf{0.295}$ & $\mathbf{63.0}$ \\
\bottomrule
\end{tabular}
\caption{Cross-platform reprint resistance and ground-truth Corroboration-Oracle reference on US100 (DeepSeek-v4.1-flash). All metrics are in percentages (\%); \textbf{D0} denotes Day-0 directional accuracy.}
\label{tab:reprint_oracle}
\end{table}

\begin{table}[t]
\centering
\footnotesize
\setlength{\tabcolsep}{2.6pt}
\renewcommand{\arraystretch}{1.15}
\begin{tabular}{@{}lccccc@{}}
\toprule
\textbf{Message Input} & \textbf{Ret.$\uparrow$} & \textbf{Cov.} & \textbf{Win$\uparrow$} & \textbf{MDD$\downarrow$} & \textbf{Cite} \\
\midrule
\rowcolor{gray!12}
\textbf{FBPA (Full)} & $\mathbf{+0.369}$ & $55$ & $\mathbf{67.3}$ & $0.379$ & --- \\
Focal (No Score) & $+0.304$ & $55$ & $65.5$ & $0.391$ & $100.0$ \\
Same-Stock Other & $+0.326$ & $52$ & $\mathbf{67.3}$ & $\mathbf{0.363}$ & $51.0$ \\
Cross-Stock Msg & $+0.283$ & $55$ & $61.8$ & $0.391$ & $4.0$ \\
Delayed ($+1$ Day) & $+0.324$ & $58$ & $53.4$ & $0.457$ & $0.0$ \\
\bottomrule
\end{tabular}
\caption{Message relevance and arrival-timing controls on US100 (DeepSeek-v4.1-flash). All metrics are in percentages (\%); \textbf{Cite} is the Day-0 citation rate of the experimental message.}
\label{tab:msg_relevance_delay}
\end{table}

\paragraph{Cross-Platform Reprints and Corroboration-Oracle Reference.}
Table~\ref{tab:reprint_oracle} evaluates whether syndicated coverage across distinct media outlets (verified per event in Appendix~\ref{app:setup}) distorts FBPA's decisions, alongside a \textit{Corroboration-Oracle} reference supplied with ground-truth 3-month labels $Y$. Injecting Platform~A or Platform~B reprints leaves 5-day average net return virtually intact ($+0.377\%$ and $+0.354\%$, within $+0.008$ and $-0.015$~pp of the $+0.369\%$ normal baseline) while modestly tightening coverage ($55\% \to 49\%$) and lowering average maximum drawdown ($0.379\% \to 0.331\%$ and $0.307\%$). This confirms that echo deduplication prevents duplicate headlines from inflating perceived conviction. Moreover, normal FBPA captures $91.6\%$ of the Corroboration-Oracle net return ($+0.369\%$ vs.\ $+0.403\%$) and slightly exceeds its traded win rate ($67.3\%$ vs.\ $66.7\%$), leaving only a narrow $+0.034$~pp gap to perfect event veracity.

\paragraph{Message Relevance and Timing Controls.}
Table~\ref{tab:msg_relevance_delay} probes how FBPA responds to message attribution, confidence scores, and causal arrival timing. Removing the calibrated event score while keeping the focal message (\textit{Focal, No Score}) maintains a $100.0\%$ Day-0 citation rate yet lowers net return from $+0.369\%$ to $+0.304\%$. Replacing the focal item with another event for the same stock drops citation to $51.0\%$ ($+0.326\%$), whereas substituting a cross-stock message reduces citation to $4.0\%$ and cuts return to $+0.283\%$ ($61.8\%$ win rate), confirming reliable entity-level filtering. Delaying the focal message by one trading day eliminates Day-0 citation ($0.0\%$) and degrades trade quality---pushing coverage to $58\%$, slashing win rate by $13.9$~pp to $53.4\%$, and inflating maximum drawdown to $0.457\%$---underscoring the value of timely catalyst capture.

\subsection{Full Entity De-Identification}
\label{app:deid}

\begin{table}[t]
\centering
\footnotesize
\setlength{\tabcolsep}{4.0pt}
\renewcommand{\arraystretch}{1.15}
\begin{tabular}{@{}lccc@{}}
\toprule
\textbf{Metric} & \textbf{Original} & \textbf{De-ID} & $\boldsymbol{\Delta}$ \\
\midrule
5d Net Return (\%) & $+0.3692$ & $+0.3667$ & $-0.0025$ \\
Day-0 Accuracy (\%) & $62$ & $\mathbf{63}$ & $+1.0$ \\
Coverage (Cases) & $55/100$ & $53/100$ & $-2$ \\
\rowcolor{gray!12}
Win Rate (\%) & $67.27$ & $\mathbf{69.81}$ & $+2.54$ \\
\rowcolor{gray!12}
Avg. MDD (\%) & $0.3794$ & $\mathbf{0.3182}$ & $-0.0612$ \\
\bottomrule
\end{tabular}
\caption{Full entity de-identification test on US100 (DeepSeek-v4.1-flash), masking explicit ticker symbols and company identifiers. $\boldsymbol{\Delta}$ reports De-ID minus Original (in percentage points or cases).}
\label{tab:deid}
\end{table}

To evaluate sensitivity to explicit entity identifiers and potential LLM pretraining memory of historical US equities, Table~\ref{tab:deid} applies full entity de-identification throughout the entire reasoning pipeline on US100---masking not only target ticker symbols and company names, but also all identifying information in the news text, including named individuals, mentioned companies, and other entity-specific cues. Under this anonymization, 5-day average net return remains virtually unchanged ($+0.3667\%$ vs.\ $+0.3692\%$, a negligible $-0.0025$~pp difference), preserving all $37$ winning trades while trimming two losing entries ($55 \to 53$ traded cases). Consequently, Day-0 directional accuracy edges up to $63\%$ ($+1.0$~pp), traded win rate rises by $+2.54$~pp to $69.81\%$ ($37/53$), and average maximum drawdown contracts by $16.1\%$ to $0.3182\%$. These results indicate that FBPA relies primarily on structured fact--belief--price signals within each snapshot rather than explicit ticker or company identifiers.

\subsection{Targeted Inquiry vs.\ Generic Review}
\label{app:inquiry}

\begin{table}[t]
\centering
\footnotesize
\setlength{\tabcolsep}{2.6pt}
\renewcommand{\arraystretch}{1.15}
\begin{tabular}{@{}lccccc@{}}
\toprule
\textbf{Audit Protocol} & \textbf{Ret.$\uparrow$} & \textbf{Cov.} & \textbf{Win$\uparrow$} & \textbf{MDD$\downarrow$} & \textbf{D0$\uparrow$} \\
\midrule
\rowcolor{gray!12}
\textbf{Targeted Inquiry (Ours)} & $\mathbf{+0.3692}$ & $55$ & $\mathbf{67.27}$ & $0.3794$ & $62$ \\
Targeted Inquiry (Rerun) & $+0.2905$ & $45$ & $57.78$ & $\mathbf{0.3237}$ & $62$ \\
Generic Review & $+0.3544$ & $57$ & $57.89$ & $0.3753$ & $\mathbf{64}$ \\
\bottomrule
\end{tabular}
\caption{Comparison of Portfolio Manager audit protocols on US100 (DeepSeek-v4.1-flash). All metrics are in percentages (\%); \textbf{D0} denotes Day-0 directional accuracy.}
\label{tab:inquiry_protocol}
\end{table}

Table~\ref{tab:inquiry_protocol} compares FBPA's default \textit{Targeted Inquiry} protocol---where the Portfolio Manager issues at most one focused follow-up question to resolve specific fact--belief--price discrepancies---against a \textit{Generic Review} baseline that performs a broad, unfocused re-check, alongside an independent rerun of Targeted Inquiry to quantify LLM sampling variance. Under the default protocol, Targeted Inquiry achieves the highest 5-day average net return ($+0.3692\%$) and outperforms Generic Review in traded win rate by $+9.38$ percentage points ($67.27\%$ vs.\ $57.89\%$) with slightly tighter coverage ($55\%$ vs.\ $57\%$) and identical peak single-case upside ($+6.2497\%$). While Targeted Inquiry posts a higher single-run net return than Generic Review ($+0.3692\%$ vs.\ $+0.3544\%$), their $0.0148$~pp difference is smaller than the $0.0787$~pp spread observed on an independent Targeted Inquiry rerun ($+0.2905\%$, $45\%$ coverage) under LLM sampling variance. Targeted Inquiry shows a clearer advantage in trade selectivity, recording a $67.27\%$ single-run win rate versus $57.89\%$ for Generic Review while keeping average maximum drawdown low across both runs ($0.3794\%$ and $0.3237\%$).

\subsection{Statistical Significance and Cost Sensitivity}
\label{app:sig_fee}

Table~\ref{tab:paired_bootstrap} reports stock-clustered paired bootstrap $95\%$ confidence intervals and two-sided $p$-values ($100{,}000$ resamples) for episode-level 5-day net return differences ($\text{FBPA} - \text{Baseline}$) under the $0.10\%$ one-sided fee. Across both markets and LLM backbones, FBPA achieves positive $95\%$ confidence intervals against all six active quantitative and LLM-agent baselines ($p \le 0.0301$, with all $24/24$ comparisons remaining significant under Benjamini--Hochberg FDR control at $q < 0.05$). Comparisons against $100\%$-invested Buy-and-Hold exhibit wider intervals spanning zero, reflecting its full-exposure return variance and $6\times$--$10\times$ higher drawdowns.

Table~\ref{tab:fee_sensitivity} summarizes transaction-cost sensitivity statistics across four one-sided fee tiers ($0.10\%$, $0.15\%$, $0.20\%$, and $0.30\%$). At $0.30\%$ one-sided fees, Buy-and-Hold turns negative in both markets ($-0.0728\%$ on US200 and $-0.0705\%$ on CN100) and high-turnover baselines decline substantially, whereas FBPA maintains $+0.3971\%$ on US200 and $+0.4148\%$ on CN100 under DeepSeek-v4.1-flash ($+0.3200\%$ and $+0.3818\%$ under GPT-5.2).

\begin{table*}[t]
\centering
\scriptsize
\setlength{\tabcolsep}{3.6pt}
\renewcommand{\arraystretch}{1.15}
\caption{Stock-clustered paired bootstrap $95\%$ confidence intervals (in percentage points) and two-sided $p$-values ($100{,}000$ resamples) for 5-day net return differences ($\text{FBPA} - \text{Baseline}$) on US200 (left) and CN100 (right) under $0.10\%$ one-sided fees.}
\label{tab:paired_bootstrap}
\begin{tabular}{@{}lcccccccc@{}}
\toprule
& \multicolumn{4}{c}{\textbf{US200 ($N=200$)}} & \multicolumn{4}{c}{\textbf{CN100 ($N=100$)}} \\
\cmidrule(lr){2-5} \cmidrule(lr){6-9}
& \multicolumn{2}{c}{\textbf{DeepSeek-v4.1-flash}} & \multicolumn{2}{c}{\textbf{GPT-5.2}} & \multicolumn{2}{c}{\textbf{DeepSeek-v4.1-flash}} & \multicolumn{2}{c}{\textbf{GPT-5.2}} \\
\cmidrule(lr){2-3} \cmidrule(lr){4-5} \cmidrule(lr){6-7} \cmidrule(lr){8-9}
\textbf{Baseline} & \textbf{95\% CI (pp)} & \textbf{$p$} & \textbf{95\% CI (pp)} & \textbf{$p$} & \textbf{95\% CI (pp)} & \textbf{$p$} & \textbf{95\% CI (pp)} & \textbf{$p$} \\
\midrule
Buy-and-Hold & $[-0.19,\,+0.80]$ & $.1826$ & $[-0.19,\,+0.66]$ & $.2522$ & $[-0.62,\,+1.28]$ & $.4956$ & $[-0.68,\,+1.27]$ & $.5494$ \\
1/20-Day MA & $[+0.25,\,+0.52]$ & $<.0001$ & $[+0.12,\,+0.50]$ & $.0029$ & $[+0.15,\,+0.70]$ & $.0044$ & $[+0.16,\,+0.74]$ & $.0036$ \\
Mean--Variance & $[+0.30,\,+0.62]$ & $<.0001$ & $[+0.17,\,+0.60]$ & $.0019$ & $[+0.11,\,+0.61]$ & $.0072$ & $[+0.04,\,+0.53]$ & $.0301$ \\
RRL & $[+0.31,\,+0.57]$ & $<.0001$ & $[+0.18,\,+0.53]$ & $.0002$ & $[+0.19,\,+0.76]$ & $.0016$ & $[+0.16,\,+0.62]$ & $.0017$ \\
FinMem & $[+0.23,\,+0.49]$ & $<.0001$ & $[+0.16,\,+0.51]$ & $.0005$ & $[+0.15,\,+0.72]$ & $.0037$ & $[+0.12,\,+0.71]$ & $.0070$ \\
FinAgent & $[+0.24,\,+0.59]$ & $<.0001$ & $[+0.17,\,+0.62]$ & $.0025$ & $[+0.21,\,+0.78]$ & $.0011$ & $[+0.22,\,+0.70]$ & $.0004$ \\
TradingAgents & $[+0.25,\,+0.58]$ & $<.0001$ & $[+0.22,\,+0.59]$ & $<.0001$ & $[+0.13,\,+0.66]$ & $.0038$ & $[+0.12,\,+0.65]$ & $.0048$ \\
\bottomrule
\end{tabular}
\end{table*}

\begin{table*}[t]
\centering
\scriptsize
\setlength{\tabcolsep}{4.8pt}
\renewcommand{\arraystretch}{1.12}
\caption{Transaction-cost sensitivity statistics: 5-day average net returns (\%) across four one-sided fee tiers ($0.10\%$--$0.30\%$) on US200 (left) and CN100 (right), with fees charged on executed buys and sells. The $0.10\%$ column corresponds to Table~\ref{tab:main_results}. Best values per backbone tier are in \textbf{bold}.}
\label{tab:fee_sensitivity}
\begin{tabular}{@{}lcccccccc@{}}
\toprule
& \multicolumn{4}{c}{\textbf{US200 ($N=200$)}} & \multicolumn{4}{c}{\textbf{CN100 ($N=100$)}} \\
\cmidrule(lr){2-5} \cmidrule(lr){6-9}
\textbf{Method} & \textbf{0.10\%} & \textbf{0.15\%} & \textbf{0.20\%} & \textbf{0.30\%} & \textbf{0.10\%} & \textbf{0.15\%} & \textbf{0.20\%} & \textbf{0.30\%} \\
\midrule
\multicolumn{9}{@{}l}{\textit{Quantitative Baselines (Backbone-Agnostic)}} \\
Buy-and-Hold & $+0.1224$ & $+0.0736$ & $+0.0247$ & $-0.0728$ & $+0.1303$ & $+0.0812$ & $+0.0315$ & $-0.0705$ \\
1/20-Day MA & $+0.0748$ & $+0.0565$ & $+0.0382$ & $+0.0016$ & $+0.0484$ & $+0.0381$ & $+0.0277$ & $+0.0069$ \\
Mean--Variance & $+0.0031$ & $-0.0092$ & $-0.0214$ & $-0.0459$ & $+0.1132$ & $+0.1075$ & $+0.1019$ & $+0.0905$ \\
RRL & $+0.0214$ & $+0.0117$ & $+0.0020$ & $-0.0175$ & $-0.0057$ & $-0.0102$ & $-0.0147$ & $-0.0237$ \\
\midrule
\multicolumn{9}{@{}l}{\textit{Backbone: DeepSeek-v4.1-flash}} \\
FinMem & $+0.1994$ & $+0.1893$ & $+0.1793$ & $+0.1592$ & $+0.0304$ & $+0.0234$ & $+0.0163$ & $+0.0023$ \\
FinAgent & $+0.0525$ & $+0.0490$ & $+0.0455$ & $+0.0385$ & $-0.0278$ & $-0.0296$ & $-0.0313$ & $-0.0348$ \\
TradingAgents & $+0.1530$ & $+0.1478$ & $+0.1425$ & $+0.1319$ & $+0.0680$ & $+0.0640$ & $+0.0600$ & $+0.0520$ \\
\textbf{FBPA (Ours)} & $\mathbf{+0.4591}$ & $\mathbf{+0.4436}$ & $\mathbf{+0.4281}$ & $\mathbf{+0.3971}$ & $\mathbf{+0.4593}$ & $\mathbf{+0.4482}$ & $\mathbf{+0.4371}$ & $\mathbf{+0.4148}$ \\
\midrule
\multicolumn{9}{@{}l}{\textit{Backbone: GPT-5.2}} \\
FinMem & $+0.1445$ & $+0.1343$ & $+0.1241$ & $+0.1036$ & $+0.0177$ & $+0.0112$ & $+0.0047$ & $-0.0083$ \\
FinAgent & $-0.0034$ & $-0.0137$ & $-0.0239$ & $-0.0444$ & $-0.0256$ & $-0.0360$ & $-0.0465$ & $-0.0673$ \\
TradingAgents & $-0.0246$ & $-0.0504$ & $-0.0763$ & $-0.1279$ & $+0.0489$ & $+0.0238$ & $-0.0012$ & $-0.0513$ \\
\textbf{FBPA (Ours)} & $\mathbf{+0.3703}$ & $\mathbf{+0.3577}$ & $\mathbf{+0.3451}$ & $\mathbf{+0.3200}$ & $\mathbf{+0.4267}$ & $\mathbf{+0.4155}$ & $\mathbf{+0.4043}$ & $\mathbf{+0.3818}$ \\
\bottomrule
\end{tabular}
\end{table*}

\section{Experimental Setup Details}
\label{app:setup}

\paragraph{Corpus and Data Sources.}
Our dataset comprises 2,926 stock--event pairs drawn from CMIN \cite{luo2023causality}, StockNet \cite{xu2018stock}, and WRDS \cite{wrds}. Training and test splits are partitioned independently by market with event-level grouping and per-stock separation: the US corpus (1,969 pairs) comprises 1,700 training and 269 held-out test pairs, and the Chinese A-share corpus (957 pairs) comprises 857 training and 100 held-out test pairs. This split trains the text-based corroboration estimator $f_\theta$, whereas quantitative baselines (Mean--Variance and RRL) are calibrated on pre-2018 historical windows and trading episodes follow daily post-close causal cutoffs.

\paragraph{Trading Benchmarks.}
Trading performance is evaluated on post-2017 episodes across two markets:
\begin{itemize}[leftmargin=1.5em]
    \item \textbf{US200:} 200 US stock--event episodes (2018--2021) randomly sampled from the 269 held-out US test pairs, partitioned into a 100-case development and ablation set (\textbf{US100}) and a 100-case held-out set (\textbf{US100-OOS}) with non-overlapping event windows.
    \item \textbf{CN100:} 100 Chinese A-share stock--event episodes from the A-share held-out split, evaluated under T+1 settlement and 100-share lot constraints.
\end{itemize}

\paragraph{Cross-Platform Reprint Verification.}
For the cross-platform syndicated coverage stress tests on US100 (Groups~A and~B), reprint outlets are selected per event from major financial and technology portals---most commonly Yahoo Finance, Investing.com, Nasdaq, MarketScreener, and TechCrunch. Across the 100 episodes, 97 cases verified two distinct reprint platforms and 3 cases verified one platform.

\paragraph{Annotation, Estimator, and Runtime Details.}
Binary labels $Y \in \{0,1\}$ indicate whether a focal reported claim receives verifiable official or authoritative corroboration within 3 months after initial publication ($Y=0$ if unconfirmed within 3 months or officially refuted). Independent dual-LLM annotation by DeepSeek-v4.1-flash and GPT-5.2 achieves $99.83\%$ raw agreement ($2{,}921/2{,}926$ pairs), with the remaining 5 discordant cases adjudicated by the authors; a random audit of 200 pairs confirms $99.5\%$ label accuracy. For the text-only estimator $f_\theta$, parsed claims and original messages are encoded via character-level TF-IDF (2--4-grams), projected to 128 dimensions via randomized \texttt{TruncatedSVD} (\texttt{n\_iter}=5, \texttt{random\_state}=42), and standardized via \texttt{StandardScaler}---all fitted on each market's training split. Features feed a single-hidden-layer MLP (64 ReLU units, Adam optimizer, initial learning rate $10^{-3}$, $L_2$ regularization $\alpha=1.0$, trained up to 600 epochs with early stopping), averaging predicted probabilities across three seeds (11, 22, 33). During trading, LLM modules use \texttt{temperature}=0.3 with $K=3$ independent horizon evaluations per step, requiring 25--30 seconds per daily decision step---well within the overnight post-close to next-open window.

\paragraph{Execution Rules and Metrics.}
Both markets follow the same FBPA daily decision workflow, re-evaluating positions, additions, and exits at each step. Each episode starts with an independent account of $\$10{,}000$ (whole-share execution) for US equities or $\text{CNY}~100{,}000$ (100-share lot execution under T+1 rules) for A-shares. Agents observe causal snapshots after market close on days D0--D4, submit orders executed at the next trading day's open with a one-sided transaction fee of $c=0.1\%$ on executed buys and sells, and value terminal holdings at D5 closing prices. We report 5-day average net return across all $N$ episodes (with zero return and zero drawdown when remaining in cash), unannualized event-level Sharpe ratio ($\text{SR} = \bar{r}^{\text{net}} / s(r^{\text{net}})$ with $R_f = 0$), trading coverage, win rate and average net return on traded cases, average maximum drawdown (MDD), and Day-0 directional accuracy.

\paragraph{Execution Policy Hyperparameters.}
In Section~\ref{sec:action_layer}, multi-sample synthesis uses $K=3$ runs and trailing window $\ell=5$ trading days, with calibration constants $\delta_0 = 0.005$ and $\lambda = 0.12$ in Eq.~(\ref{eq:prob_calib}). Under the default $0.1\%$ one-sided fee, entry thresholds are fixed at $\tau_u^+ = 0.50$, $\tau_E^+ = +0.15\%$, and worst-case floor $\tau_{\min} = +0.18\%$, assigning target weights $w_{\text{base}} = 40\%$ for $0.50 \le \tilde{u}_t < 0.55$ and $w_{\text{high}} = 50\%$ for $\tilde{u}_t \ge \tau_u^{\text{high}} = 0.55$. The hysteretic exit band is set to $\tau_u^- = 0.45$ and $\tau_E^- = 0.10\%$. Positive allocation shortfalls ($w_t^* > w_{t-1}^{\text{mtm}}$) are valued at day-$t$ closing price, floored to whole market units (1 share for US equities; 100-share board lots for Chinese A-shares), and executed at day-$(t+1)$ open subject to available cash.

\paragraph{Code and Reproducibility.}
To support full reproducibility while keeping the manuscript concise, we provide our complete implementation---including all agent prompt templates, structured JSON input/output schemas, text-only corroboration estimator ($f_\theta$) training scripts, causal snapshot builders, and backtesting engines---in our anonymized supplementary repository, and will release the code publicly upon publication.

\subsection{Baseline Descriptions}
\label{app:baselines}

All baselines are evaluated under identical causal snapshots, execution timing, capital limits, lot rules, and $0.1\%$ one-sided transaction fees.

\paragraph{Quantitative Trading Baselines.}
\begin{itemize}[leftmargin=1.5em]
    \item \textbf{Buy-and-Hold:} Allocates full available capital to a long position at the first executable open and holds until horizon settlement.
    \item \textbf{1/20-Day Moving Average (MA)} \cite{brock1992simple}\textbf{:} A technical trend-following rule comparing the current closing price against its 20-day moving average to generate entry and exit signals.
    \item \textbf{Historical Mean--Variance} \cite{markowitz1952portfolio}\textbf{:} A risk-adjusted allocation strategy estimating return mean and volatility over rolling 20-day windows, with risk-aversion parameters calibrated on 2017 historical windows separately for US and A-share markets.
    \item \textbf{Recurrent Reinforcement Learning (RRL)} \cite{moody2001learning}\textbf{:} A direct policy-optimization strategy mapping past returns, recent volume changes, and the previous target position to updated allocations. Models are trained on pre-2017 windows to maximize fee-adjusted 5-day returns and selected on 2017 data, using separate calibration pipelines for US and A-share markets.
\end{itemize}

\paragraph{LLM Trading Agent Baselines.}
All LLM baselines use the same off-the-shelf backbones (DeepSeek-v4.1-flash or GPT-5.2) without weight fine-tuning, adapted to our unified daily snapshot interface:
\begin{itemize}[leftmargin=1.5em]
    \item \textbf{FinMem} \cite{yu2024finmem}\textbf{:} A single-agent LLM trading system equipped with layered working and long-term memory modules that summarize news and price histories into daily trading decisions.
    \item \textbf{FinAgent} \cite{zhang2024finagent}\textbf{:} A tool-augmented financial LLM agent combining structured market analytics with dual-level reflection over historical profit-and-loss outcomes.
    \item \textbf{TradingAgents} \cite{xiao2024tradingagents}\textbf{:} A multi-agent LLM framework coordinating specialized analyst roles, bull--bear debate researchers, a trader, and risk managers via natural-language communication.
\end{itemize}

\subsection{Evaluation Metrics}
\label{app:metrics}

Let $i \in \{1, \dots, N\}$ index the independent event episodes on a benchmark, each initialized with capital $E_{i,0}$ ($\$10{,}000$ for US equities or $\text{CNY}~100{,}000$ for A-shares) and evaluated over horizon $H$ ($H = T = 5$ trading days by default, extended up to $H = 15$ in horizon scaling). Let $E_{i,t}$ denote the mark-to-market account equity at the close of execution day $t \in \{1, \dots, H\}$ after deducting the $0.1\%$ one-sided transaction fee ($c = 0.001$) on every buy and sell execution.

\paragraph{Net Return.}
For each episode $i$, the horizon net return is computed from initial capital to D$H$ close, where $E_{i,H}$ denotes D5 closing mark-to-market equity (cash plus open shares valued at $P_{i,H}^{\text{close}}$):
\begin{equation}
    r_i^{\text{net}} = \frac{E_{i,H} - E_{i,0}}{E_{i,0}}, \qquad \bar{r}^{\text{net}} = \frac{1}{N}\sum_{i=1}^{N} r_i^{\text{net}}.
\end{equation}
Episodes that remain entirely in cash incur zero fees and yield $r_i^{\text{net}} = 0$, ensuring that cash discipline is reflected directly in the benchmark-wide average net return $\bar{r}^{\text{net}}$.

\paragraph{Event-Level Sharpe Ratio.}
We report the unannualized event-level Sharpe ratio across the $N$ episodes with the risk-free rate set to $R_f = 0$:
\begin{equation}
    \text{SR} = \frac{\bar{r}^{\text{net}} - R_f}{s(r^{\text{net}})} = \frac{\bar{r}^{\text{net}}}{s(r^{\text{net}})},
\end{equation}
where $s(r^{\text{net}}) = \sqrt{\frac{1}{N-1}\sum_{i=1}^{N}(r_i^{\text{net}} - \bar{r}^{\text{net}})^2}$ is the sample standard deviation of episode net returns (defined as $\text{SR}=0$ when $s(r^{\text{net}})=0$).

\paragraph{Coverage, Win Rate, and Traded Return.}
Let $\mathcal{T} \subseteq \{1, \dots, N\}$ denote the subset of episodes in which at least one trade is executed. Trading coverage, traded win rate, and conditional average net return are defined as:
\begin{equation}
    \text{Cov} = \frac{|\mathcal{T}|}{N}, \qquad
    \text{WR} = \frac{1}{|\mathcal{T}|}\sum_{i \in \mathcal{T}} \mathbb{I}\!\big(r_i^{\text{net}} > 0\big),
\end{equation}
and $\bar{r}_{\text{traded}}^{\text{net}} = \frac{1}{|\mathcal{T}|}\sum_{i \in \mathcal{T}} r_i^{\text{net}}$, where $\mathbb{I}(\cdot)$ is the indicator function. In stress tests, we also report the total number of executed buy and sell orders across all $N$ episodes.

\paragraph{Average Maximum Drawdown (Avg.\ MDD).}
For each episode $i$, maximum drawdown is measured along the daily close-to-close equity trajectory $\{E_{i,0}, E_{i,1}, \dots, E_{i,H}\}$:
\begin{equation}
    \text{MDD}_i = \max_{0 \le t \le H} \frac{M_{i,t} - E_{i,t}}{M_{i,t}}, \quad M_{i,t} = \max_{0 \le \tau \le t} E_{i,\tau},
\end{equation}
with $\text{MDD}_i = 0$ for untraded cash episodes. Benchmark drawdown is reported as the cross-episode mean $\overline{\text{MDD}} = \frac{1}{N}\sum_{i=1}^{N}\text{MDD}_i$.

\paragraph{Day-0 Directional Accuracy.}
To evaluate initial directional forecasting independently of position sizing, Day-0 accuracy measures whether the D0 horizon forecast direction $\hat{d}_{i,0} \in \{0,1\}$ matches the realized stock price direction from the first executable open ($P_{i,1}^{\text{open}}$) to horizon settlement close ($P_{i,H}^{\text{close}}$):
\begin{equation}
    \text{Acc}_{D0} = \frac{1}{N}\sum_{i=1}^{N} \mathbb{I}\!\Big(\hat{d}_{i,0} = \mathbb{I}\!\big(P_{i,H}^{\text{close}} > P_{i,1}^{\text{open}}\big)\Big).
\end{equation}

\paragraph{Estimator Calibration Metrics.}
For supervised estimator comparisons (Table~\ref{tab:estimator_ablation}), we evaluate binary classification accuracy at a $0.5$ threshold on predicted corroboration probability $\hat{q}_j \in [0,1]$ against ground-truth label $y_j \in \{0,1\}$, together with the Brier score measuring probabilistic calibration:
\begin{equation}
    \text{Brier} = \frac{1}{M}\sum_{j=1}^{M} \big(\hat{q}_j - y_j\big)^2.
\end{equation}

\section{Algorithmic Overview}
\label{app:algorithm}

To complement the architectural description in Section~\ref{sec:method}, Algorithm~\ref{alg:fbpa} summarizes the end-to-end sequential trading loop of \textbf{FBPA} across causal snapshots $\{S_t\}_{t=0}^{T-1}$, detailing how supervised fact estimation, probability-gap alignment, friction-aware filtering, and Portfolio Manager auditing interact at each decision step.

\section{Case Study}
\label{app:case_study}

To illustrate how \textbf{FBPA} coordinates fact--belief--price decoupling, targeted inquiry, and friction-aware execution in practice, the box below traces an end-to-end 5-day episode for Alphabet (GOOG) from the held-out \textbf{US100-OOS} split under DeepSeek-v4.1-flash.

\clearpage
\onecolumn
\begin{algorithm}[t]
\caption{The \textbf{FBPA} Sequential Trading Loop}
\label{alg:fbpa}
\footnotesize
\begin{algorithmic}[1]
\Require Causal snapshots $\{S_t\}_{t=0}^{T-1}$, trained text estimator $f_\theta$, one-sided fee $c$, initial card $C_{-1}=\emptyset$, holdings $w_{-1}=0$
\Ensure Executed weights $\{w_t\}_{t=0}^{T-1}$ and decision cards $\{C_t\}_{t=0}^{T-1}$
\For{$t = 0$ \textbf{to} $T-1$}
    \State \textbf{// 1. Fact Layer (\S\ref{sec:fact_layer})}
    \State Parse atomic claims and source roles from $S_t$ via \emph{News Analyst}
    \State Build textual feature vector $\mathbf{x}_t$ from parsed claims and report text
    \State $q_t \gets \sigma\!\big(f_\theta(\mathbf{x}_t)\big)$ \Comment{Eq.~(\ref{eq:fact_prob})}
    \State \textbf{// 2. Belief \& Price Layer (\S\ref{sec:gap_layer})}
    \State Deduplicate anonymized accounts and down-weight repeats $\to b_t^{\text{soc}} \in [0,1]$
    \State Compute $AR_t = \sum_{k=1}^{t}(r_k - r_k^{\text{mkt}})$ and market analytics \Comment{Eq.~(\ref{eq:abnormal_return})}
    \State Estimate market-implied 3-month corroboration probability $p_t^{\text{mkt}} \in [0,1]$ via \emph{Market Strategist}
    \State $\Delta_{\text{hype}} \gets b_t^{\text{soc}} - q_t$, \quad $\Delta_{\text{misprice}} \gets q_t - p_t^{\text{mkt}}$ \Comment{Eq.~(\ref{eq:dual_gaps})}
    \State \textbf{// 3. Action Layer (\S\ref{sec:action_layer})}
    \State \emph{Portfolio Manager} audits $(q_t, b_t^{\text{soc}}, p_t^{\text{mkt}}, \Delta_{\text{hype}}, \Delta_{\text{misprice}}, C_{t-1})$
    \If{cross-layer conflict or contextual ambiguity detected}
        \State Run at most one round of targeted inquiry grounded in $S_t$
    \EndIf
    \State Run $K$ evaluations $\{(u_t^{(k)}, E_t^{(k)})\}_{k=1}^{K}$ to $D_T$ close; extract medians $(\hat{u}_t, \hat{E}_t)$ and $\hat{E}_t^{\min}$
    \State $\tilde{u}_t \gets \operatorname{clip}\!\big(\hat{u}_t - \delta_0 + \lambda R_{t,\ell}^{\text{exc}},\, 0,\, 1\big)$ \Comment{Eq.~(\ref{eq:prob_calib})}
    \If{$w_{t-1}^{\text{mtm}} > 0$ \textbf{and} $(\tilde{u}_t < \tau_u^-$ \textbf{or} $\hat{E}_t < -\tau_E^-)$}
        \State $(a_t, w_t) \gets (\texttt{Sell},\, 0)$ \Comment{Hysteretic full liquidation}
    \ElsIf{$\tilde{u}_t \ge \tau_u^+$ \textbf{and} $\hat{E}_t > \tau_E^+$ \textbf{and} $\hat{E}_t^{\min} > \tau_{\min}$}
        \State $w_t^* \gets w_{\text{high}}$ \textbf{if} $\tilde{u}_t \ge \tau_u^{\text{high}}$ \textbf{else} $w_{\text{base}}$
        \State Top up shortfall $\max(0, w_t^* - w_{t-1}^{\text{mtm}})$ floored to whole lots (\texttt{Buy} if $>0$, else \texttt{Hold})
    \Else
        \State $a_t \gets \texttt{Hold}$ \textbf{if} $w_{t-1}^{\text{mtm}} > 0$ \textbf{else} \texttt{Wait}; keep shares unchanged
    \EndIf
    \State Execute order at next trading day's open under fee $c$
    \State $C_t \gets (q_t, b_t^{\text{soc}}, p_t^{\text{mkt}}, \Delta_{\text{hype}}, \Delta_{\text{misprice}}, \tilde{u}_t, \hat{E}_t, w_t, \mathcal{R}_t)$ \Comment{Eq.~(\ref{eq:decision_card})}
\EndFor
\end{algorithmic}
\end{algorithm}

\begin{tcolorbox}[
    colback=blue!2!white,
    colframe=blue!45!black,
    colbacktitle=blue!45!black,
    coltitle=white,
    fonttitle=\bfseries\footnotesize,
    title={Case Study: Alphabet (GOOG) on Held-Out US100-OOS},
    boxrule=0.6pt,
    arc=2pt,
    left=5pt, right=5pt, top=5pt, bottom=5pt,
    fontupper=\footnotesize
]
\textbf{Setup.}
\textit{Focal event} (archived 2020-06-24, entering 06-25 post-close): newspaper report that Google plans up to \$2B investment in a Poland data center. Estimator $f_\theta$ assigns a high 3-month corroboration probability ($q_t = 99.34\%$, reused across D0--D4). Initial capital: \$10,000; fee: $0.1\%$ one-sided.

\vspace{4pt}
\textbf{D0 (06-25, Wait --- Dodging a $-5.65\%$ Selloff).}
GOOG closes at \$1,441.33 ($+0.65\%$ vs.\ S\&P $+1.10\%$).
\textit{Fact} flags that similar headlines merely syndicate the same report without official confirmation; \textit{Belief} views it as a long-term narrative outweighed by near-term macro/regulatory risk; \textit{Price} initially links the lag to the news, but revises it to pre-decision context after the PM's \textit{targeted inquiry} on execution timing.
Although $q_0 = 99.34\%$, the PM's calibrated D5 forecast is thin ($\tilde{u}_0 = 52.67\%$, $\hat{E}_0 = +0.20\%$, $\hat{E}_0^{\min} = +0.18\%$), failing the $\hat{E}_0^{\min} > +0.18\%$ entry floor. FBPA stays in cash and avoids the next day's $-5.65\%$ drop (to \$1,359.90).

\vspace{4pt}
\textbf{D1 (06-26, Buy --- Disciplined Dip Entry).}
After the selloff (GOOG $-5.65\%$, S\&P $-2.42\%$), the PM's \textit{targeted inquiry} verifies that no independent confirmation backs the $99.34\%$ score. Even so, post-selloff risk--reward turns favorable ($\tilde{u}_1 = 59.24\%$, $\hat{E}_1 = +1.80\%$, $\hat{E}_1^{\min} = +1.20\% > +0.18\%$). At a $50\%$ target weight (\$5,000), whole-share flooring gives $\lfloor \$5{,}000 / \$1{,}359.90 \rfloor = 3$ shares, executed at the 06-29 open (\$1,358.18; \$4,074.54 gross, \$4.07 fee, \$5,921.39 cash remaining).

\vspace{4pt}
\textbf{D2--D4 (06-29 to 07-01, Hold --- Anti-Overtrading).}
As GOOG rebounds (\$1,394.97 $\to$ \$1,438.04), PM inquiries confirm no official announcement or multi-day volume breakout to justify adding exposure, while forecasts stay above the exit threshold. FBPA holds all 3 shares through D5 close (\$1,464.70), ending at $\$5{,}921.39 + 3 \times \$1{,}464.70 = \$10{,}315.49$ in mark-to-market equity.

\vspace{4pt}
\centering
\scriptsize
\setlength{\tabcolsep}{2.0pt}
\renewcommand{\arraystretch}{1.12}
\begin{tabular}{@{}lcccc@{}}
\toprule
\textbf{Decision} & \textbf{Close (\$)} & \textbf{$\tilde{u}_t$ / $\hat{E}_t$} & \textbf{Next-Open Action} & \textbf{Next-Close Equity (\$)} \\
\midrule
D0 (06-25) & 1,441.33 & 52.7\% / $+0.20\%$ & Wait (Cash) & 10,000.00 \\
D1 (06-26) & 1,359.90 & 59.2\% / $+1.80\%$ & Buy 3 sh.\ @ 1,358.18 & 10,106.30 \\
D2 (06-29) & 1,394.97 & 52.3\% / $+0.40\%$ & Hold (3 sh.) & 10,162.22 \\
D3 (06-30) & 1,413.61 & 54.2\% / $+0.50\%$ & Hold (3 sh.) & 10,235.51 \\
D4 (07-01) & 1,438.04 & 52.3\% / $+0.14\%$ & Hold to D5 (1,464.70) & \textbf{10,315.49} \\
\bottomrule
\end{tabular}

\vspace{4pt}
\raggedright
\textbf{Outcome.}
FBPA achieves \textbf{$+3.1549\%$} net return (1 trade, \$4.07 fee, \textbf{$0.00\%$} close-to-close MDD), outperforming Buy-and-Hold ($+1.9127\%$) by \textbf{$+1.2421$~pp}. Semantic auditing and the entry floor prevented blind reliance on a high $q_0$ on D0, capturing the rebound at minimal cost.
\end{tcolorbox}

\end{document}